\documentclass[10pt,twocolumn,letterpaper]{article}

\usepackage[pagenumbers]{cvpr}
\usepackage{cuted}
\usepackage{placeins}

\input{sections/_preamble}
\usepackage{fontawesome5}

\author{Zihang Lin$^{1}$ \quad Aditi Tiwari$^{1}$ \quad Zhenhailong Wang$^{2\dagger}$ \quad Heng Ji$^{1\dagger}$\\
$^{1}$University of Illinois Urbana-Champaign \quad $^{2}$Westlake University\\
{\tt\small \{zihangl3, aditit5, hengji\}@illinois.edu, wangz@westlake.edu.cn}\\[3pt]
{\small\href{https://github.com/jeffreylin122/Active-Spatial-Reasoning-Beyond-Local-Perception}{\faGithub\ Code}\quad\href{https://huggingface.co/datasets/jeffreylin1222/BeyondSight}{\raisebox{-0.18em}{\includegraphics[height=0.95em]{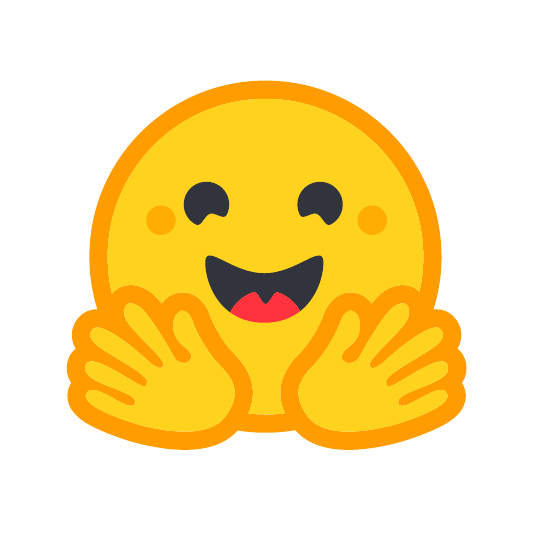}}\ Dataset}}
}

\begin{document}
\maketitle
{\renewcommand{\thefootnote}{\fnsymbol{footnote}}\footnotetext[2]{Equal advising.}}

\begin{strip}
  \centering
  \vspace{-2.2em}
  \includegraphics[width=\textwidth]{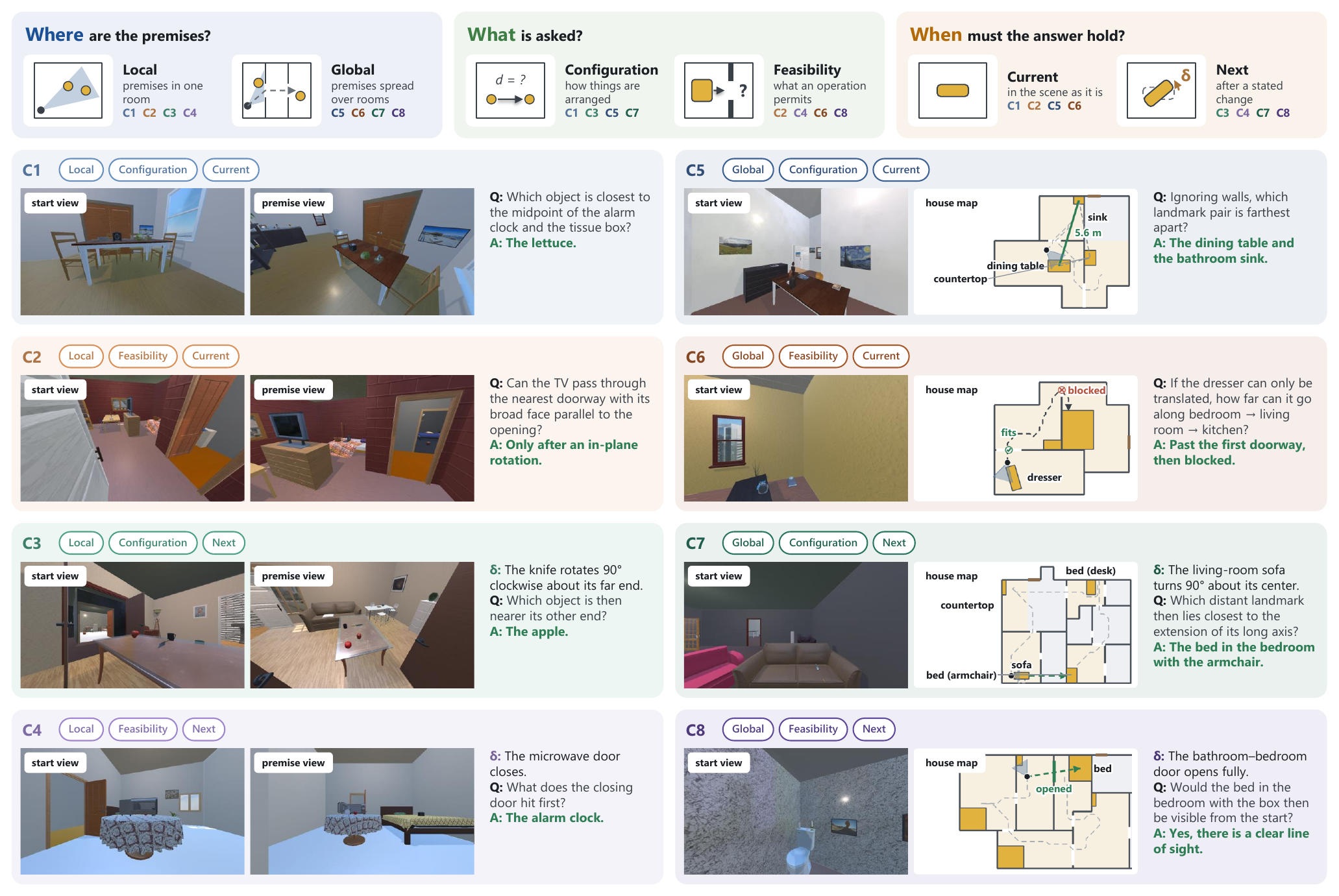}
  \vspace{-1.6em}
  \captionsetup{hypcap=false}
  \captionof{figure}{\textbf{\bench{} crosses three binary dimensions into eight categories.}
  Top: the two values of each dimension.
  Bottom: one episode per category (Local left, Global right) with its start view and either the view that shows the premises (Local) or the house map (Global; premise rooms shaded, premises in yellow, start pose with its view cone), the stated change $\delta$ for Next questions, and the shortened question with its correct answer.}
  \captionsetup{hypcap=true}
  \label{fig:overview}
  \vspace{0.6em}
\end{strip}

\begin{abstract}
Recent benchmarks often frame spatial intelligence as a perception-centric task. Even within an active perception-action loop, actions often serve to obtain a local view that makes the answer directly apparent. Many real-world spatial questions, however, admit no such view: their premises may be distributed across rooms, their answers may depend on operations that have not yet been performed, or they may hold only after changes that have not yet happened.
Answering such questions requires agents to acquire views of the relevant premises, recover their geometry in 3D, and integrate this evidence to infer spatial relationships and outcomes.
We formalize this setting as active spatial reasoning beyond local perception, in which the views show only premises, never the answer, and introduce \bench{}, a benchmark for this task with 2{,}000 episodes in 763 ProcTHOR houses.
Across twelve vision-language models, the open models score near chance, mostly because they never acquire the evidence.
GPT-6 Astra reaches 57.0\%, yet even with the premises in view, it measures metric relations in the image plane.
Agentic harnesses that add planning, memory and depth tools do not close this gap.
Further analysis shows that agents are especially vulnerable on Global questions, whose premises lie in other rooms: plans name the right rooms but are not carried out, and memory does not track which premises were found.
What agents lack is closed-loop execution of their plans, a memory that indexes the premises in 3D, and view selection that avoids perspective distortion of distances and angles.
\end{abstract}

\section{Introduction}
\label{sec:intro}

Will a 10-meter cable reach from the PC in the home office to the TV in the living room? Answering this type of question requires more than finding a single good view. An embodied agent must inspect the endpoints, trace the route through intervening rooms and doorways, and recover the geometry needed to estimate its length.
More generally, answering spatial questions often requires agents to actively acquire relevant views, recover the spatial premises in 3D, and combine them to infer relationships and outcomes beyond what is directly observed. We study whether agents can acquire the visual evidence for a spatial problem and then reason from it to an answer that no view shows.

Existing benchmarks require only one of the two.
Spatial reasoning benchmarks give the model its views, from single images to indoor videos~\cite{yang2025vsibench}, long streams~\cite{yang2025cambrians} and views that were never shown~\cite{wang2025mindcube}, so the evidence is always acquired for the model.
On such benchmarks, small models trained for spatial reasoning now rival frontier models: VST-7B-RL scores 86.5\% on CV-Bench~\cite{tong2024cambrian1}, against 76.0\% for GPT-4o~\cite{yang2025vst}.
Embodied benchmarks instead hand the camera to the agent~\cite{das2018eqa,majumdar2024openeqa,jiang2025expressbench,zhao2026espire}.
Most recently, ESI-Bench~\cite{esibench} frames embodied spatial intelligence as a \emph{perception-action loop}, in which the agent acts until a view reveals what was unseen, such as an occluded object or the content of a box.
In this loop, the right view reveals the answer, so acquiring the evidence and answering coincide.

\begin{table*}[t]
  \centering
  \caption{\textbf{Comparison with spatial reasoning and embodied benchmarks.}
  Active: the model chooses its own views.
  Where: premises in several rooms or long streams.
  What: whether a placement, passage, route or line of sight exists.
  When: a change that never happens.
  View $\neq$ ans.: the views show the premises but never the answer.
  Factorial: the three dimensions are crossed.
  \pmark{}: partly.}
  \label{tab:comparison}
  \small
  \setlength{\tabcolsep}{3.5pt}%
  \renewcommand{\arraystretch}{0.92}%
  \begin{tabular*}{\textwidth}{@{\extracolsep{\fill}}llcccccc@{}}
    \toprule
    Benchmark & Type & Active & Where & What & When & View $\neq$ ans. & Factorial \\
    \midrule
    VSI-Bench~\cite{yang2025vsibench}            & Spatial  & \xmark & \pmark & \xmark & \xmark & \pmark & \xmark \\
    VSI-SUPER~\cite{yang2025cambrians}           & Spatial  & \xmark & \cmark & \xmark & \xmark & \pmark & \xmark \\
    OST-Bench~\cite{lin2025ostbench}             & Spatial  & \xmark & \cmark & \xmark & \xmark & \pmark & \xmark \\
    SPACE~\cite{ramakrishnan2025space}           & Spatial  & \xmark & \cmark & \xmark & \pmark & \pmark & \xmark \\
    RoboSpatial~\cite{song2025robospatial}       & Spatial  & \xmark & \xmark & \cmark & \xmark & \xmark & \xmark \\
    SSI-Bench~\cite{yang2026ssibench}            & Spatial  & \xmark & \xmark & \pmark & \xmark & \xmark & \xmark \\
    SAT~\cite{ray2025sat}                        & Spatial  & \xmark & \xmark & \xmark & \cmark & \pmark & \xmark \\
    OmniSpatial~\cite{jia2026omnispatial}        & Spatial  & \xmark & \xmark & \pmark & \cmark & \pmark & \xmark \\
    MindCube~\cite{wang2025mindcube}             & Spatial  & \xmark & \cmark & \xmark & \cmark & \cmark & \xmark \\
    MindEdit-Bench~\cite{yu2026mindedit}         & Spatial  & \xmark & \xmark & \xmark & \cmark & \cmark & \xmark \\
    Physion~\cite{bear2021physion}, CLEVRER~\cite{yi2020clevrer} & Physical & \xmark & \xmark & \xmark & \cmark & \cmark & \xmark \\
    \midrule
    EQA~\cite{das2018eqa}, OpenEQA~\cite{majumdar2024openeqa} & Embodied & \cmark & \pmark & \xmark & \xmark & \xmark & \xmark \\
    E3VS-Bench~\cite{sakamoto2026e3vs}           & Embodied & \cmark & \xmark & \xmark & \xmark & \xmark & \xmark \\
    ESPIRE~\cite{zhao2026espire}                 & Spatial+Embodied & \xmark & \xmark & \pmark & \xmark & \xmark & \xmark \\
    CHAIN~\cite{wu2026chain}                     & Embodied & \cmark & \xmark & \pmark & \xmark & \xmark & \xmark \\
    SpatialAct~\cite{liu2026spatialact}          & Spatial+Embodied & \xmark & \xmark & \cmark & \pmark & \xmark & \xmark \\
    ESI-Bench~\cite{esibench}                    & Spatial+Embodied & \cmark & \cmark & \pmark & \pmark & \pmark & \xmark \\
    \midrule
    \textbf{\bench{} (ours)} & \textbf{Spatial+Embodied} & \cmark & \cmark & \cmark & \cmark & \cmark & \cmark \\
    \bottomrule
  \end{tabular*}
\end{table*}

Many spatial questions, however, have no view that reveals the answer.
Which of two rooms lies farther from a third concerns premises that never share a view, whether a box fits into a cabinet concerns an operation that is never performed, and what a closing door would hit first concerns a change that never happens.
We frame this setting as \emph{active spatial reasoning beyond local perception}: its views show the premises, never the answer.
The perception-action loop covers only acquiring the views, and we ask whether agents that acquire them also recover the premises in 3D and integrate them into an answer.

To answer this question, we introduce \bench{}, a benchmark of 2{,}000 episodes in 763 ProcTHOR houses (\cref{fig:overview}).
An agent starts from a view that shows a named object but not all premises, collects further views by moving, turning, looking up or down and crouching, and then answers a multiple-choice question.
The questions vary along three dimensions that apply to any spatial question: \emph{where} the premises lie, in one room (Local) or across rooms (Global); \emph{what} is asked, how things are arranged (Configuration) or what the arrangement permits (Feasibility); and \emph{when} the answer must hold, now (Current) or after a stated change (Next).
Crossing the dimensions yields eight categories, each with five paradigms that pose distinct questions.

Evaluating twelve vision-language model (VLM) agents on \bench{}, we find that the eleven open models score near chance, including those trained for spatial reasoning, while GPT-6 Astra reaches 57.0\%.
To explain both results, we locate each failure at the step where it occurs.
Most open models never acquire the evidence, because five cannot carry out their actions and the others rarely leave the start room or change their viewpoint.
Those that do reach the premises of a Local question still answer at chance, so spatial skill learned on given views does not transfer to views that an agent must collect and read itself.
GPT-6 Astra reaches the premises of 89.6\% of Local episodes, yet answers 36.4\% of them wrongly, and 67.9\% of its errors on metric questions pick the option that would be correct if the relation were measured in the image.
With the premises in view, even the frontier model thus measures metric relations in the image plane, a failure we call \emph{image-plane anchoring}; on Global questions, it also misses premises or fails to combine them.

We further ask whether agentic harnesses, which add planning, memory and tools to a VLM, close these gaps.
We adapt VISTA~\cite{han2026vista}, which keeps an archive of past views and a written scene model, and SpatialClaw~\cite{spatialclaw2026}, which plans from the start view and writes code that calls depth and segmentation tools, to three open backbones.
Neither raises accuracy, and a component-wise analysis shows why.
SpatialClaw's plans name every premise room in up to 91\% of Global episodes, yet the agent stops before entering them in 43--87\% of episodes, a gap between plan and action that we call \emph{weak plan-action coupling}.
VISTA's memory records views and free-text notes but not which premises have been found or where they lie, and this \emph{unindexed memory} neither directs the search nor relates the premises of Global questions.
Depth tools return measurements, but often of a region other than the premise, a failure we call \emph{unbound measurement}.

Together, these results show where the path from acquiring evidence to answering breaks.
What fails is turning a plan into the actions that gather the premises, keeping the gathered premises in a form that can be related, and reading their metric relations in 3D.
Fixing these failures calls for closed-loop execution of plans, memories indexed by the premises, and view selection that avoids perspective distortion of distances and angles.

In summary, our contributions are:
\begin{itemize}
  \item A task formulation of \emph{active spatial reasoning beyond local perception}, in which the views show only premises, never the answer, and \bench{}, a benchmark of 2{,}000 episodes in eight categories that cross ``where'', ``what'' and ``when'' to study it (\cref{sec:dataset}).
  \item A stage-wise failure analysis of twelve VLM agents that exposes three failures: spatial skill learned on given views does not transfer to views the agent collects itself, agents that acquire the evidence still misread it, and even the frontier model reads metric relations in the image plane, which we call \emph{image-plane anchoring} (\cref{sec:analysis}).
  \item A component-wise analysis of two agentic harnesses that exposes \emph{weak plan-action coupling}, \emph{unindexed memory} and \emph{unbound measurement} (\cref{sec:harness}).
\end{itemize}

\begin{figure*}[t]
  \centering
  \includegraphics[width=\textwidth]{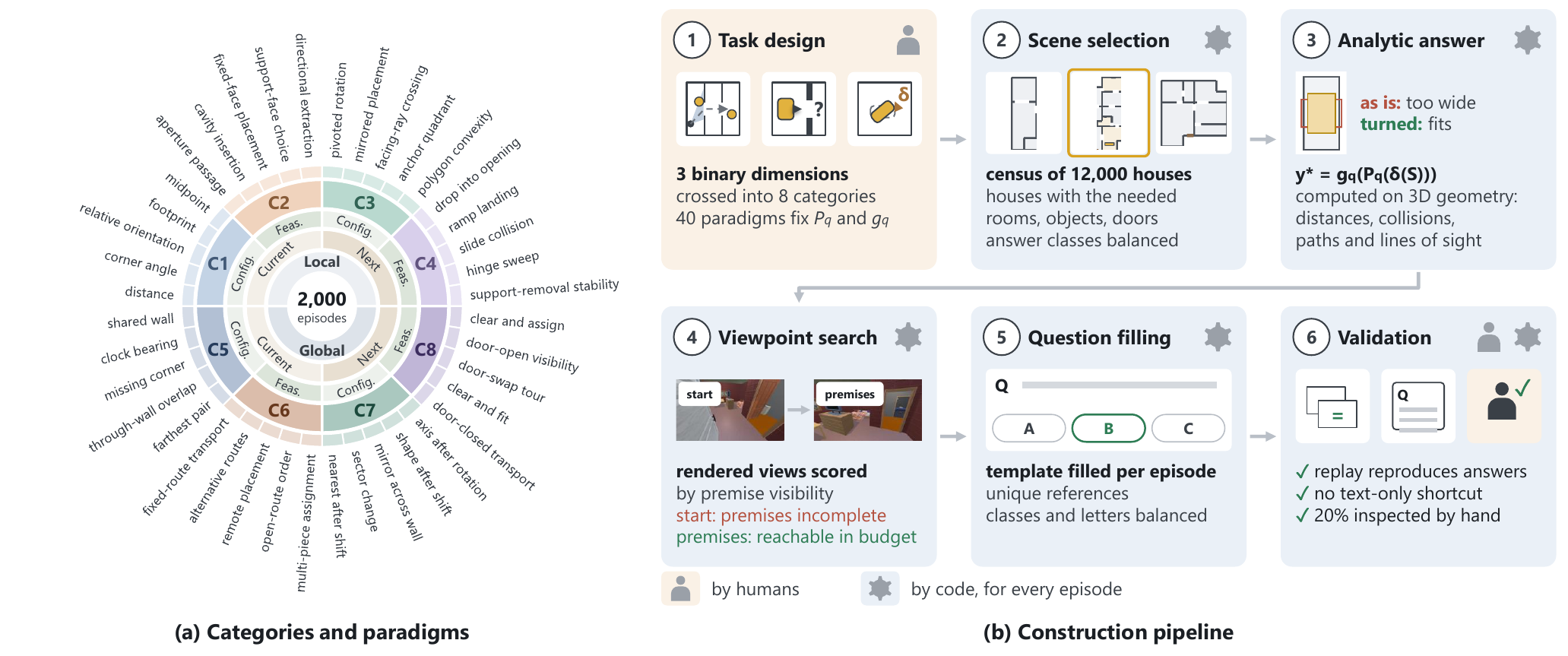}
  \caption{\textbf{\bench{} has 2{,}000 episodes in 8 categories and 40 paradigms, and every episode passes the same construction pipeline.}
  (a)~From the center out: \dwhere{} (Local, Global), \dwhen{} (Current, Next), \dwhat{} (Configuration, Feasibility), the eight categories of 250 episodes, and their 40 paradigms of 50 episodes each.
  (b)~The construction pipeline: humans design the three binary dimensions, the eight categories they cross into and the 40 paradigms; code then builds and validates every episode, and humans also inspect 20\% of each paradigm.}
  \label{fig:benchmark}
\end{figure*}

\section{Related Work}
\label{sec:related}
Prior work evaluates spatial reasoning either from views chosen for the model or by agents that choose their own views (\cref{tab:comparison}), and has recently added agentic harnesses on top of both.
\textit{i.~Spatial reasoning benchmarks.}
VSI-Bench~\cite{yang2025vsibench} asks for distances, sizes and routes from indoor videos, VSI-SUPER~\cite{yang2025cambrians} and OST-Bench~\cite{lin2025ostbench} extend this to long or online streams, and SPACE~\cite{ramakrishnan2025space} adapts tasks from cognitive science.
Others ask what a scene permits~\cite{song2025robospatial,yang2026ssibench}, how it changes under actions~\cite{ray2025sat,jia2026omnispatial}, what lies outside the given views~\cite{wang2025mindcube} or what follows a counterfactual edit~\cite{yu2026mindedit}, and physical prediction benchmarks ask what happens next in a recorded scene~\cite{bear2021physion,yi2020clevrer}.
In all of them, the observations are fixed in advance, whereas \bench{} asks such questions of an agent that collects its own views.
\textit{ii.~Embodied and active benchmarks.}
Active perception chooses where a sensor should look~\cite{bajcsy1988active,aloimonos1988active}, embodied question answering lets an agent move through a house before it answers~\cite{das2018eqa,majumdar2024openeqa,jiang2025expressbench}, E3VS-Bench~\cite{sakamoto2026e3vs} asks an agent to choose viewpoints in reconstructed scenes, EmbodiedBench~\cite{yang2025embodiedbench} and EmbodiedEval~\cite{cheng2025embodiedeval} score household tasks, and ESPIRE~\cite{zhao2026espire}, CHAIN~\cite{wu2026chain}, SpatialAct~\cite{liu2026spatialact} and ESI-Bench~\cite{esibench} add manipulation.
ESI-Bench frames embodied spatial intelligence as a perception-action loop and shows that action blindness dominates perceptual blindness, but in these benchmarks the answer is mostly a fact that a well-chosen view or interaction reveals, such as whether an object lies inside a container.
In \bench{}, the loop only gathers the premises: the answers are derived rather than revealed.
\textit{iii.~Agentic harnesses.}
Recent agents improve spatial answers with tools and memory: SpatialClaw~\cite{spatialclaw2026} plans and then writes code that calls depth and segmentation tools on given frames, and VISTA~\cite{han2026vista} keeps a lossless archive of past views and a scene model it can revise.
We adapt both to \bench{} and analyze what each of their components contributes once the views are no longer given (\cref{sec:harness}).

\section{\bench{}}
\label{sec:dataset}

\bench{} is a benchmark of 2{,}000 episodes for active spatial reasoning beyond local perception, in 8 categories and 40 paradigms of 50 episodes each, set in 763 houses (\cref{fig:benchmark}(a)).
It is built on one principle: \textit{the views show the premises, never the answer}.

\subsection{Benchmark Setup}
\label{sec:setup}
An episode is a tuple $(S, s_0, q, \mathcal{Y}, y^\ast)$: a furnished house $S$, the agent's initial position, heading, camera pitch and posture $s_0$, a spatial question $q$, and three answer options $\mathcal{Y}$ with the correct label $y^\ast$.
Houses come from ProcTHOR~\cite{deitke2022procthor}, procedurally generated houses of one to ten rooms in AI2-THOR~\cite{kolve2017ai2thor}, of which \bench{} uses 763.
At each turn, the agent sees the current egocentric RGB view, up to five previous views, and its own action history and reasoning.
It then issues one of ten actions: move forward, backward, left or right by 0.25\,m (collision-constrained); turn left or right by 15$^\circ$; look up or down by 15$^\circ$; crouch; or stand.
The episode ends when the agent stops with an answer $\hat{y}$, which it may do after at least three navigation actions, or when it exhausts its budget $T_{\max}$ and makes one forced choice.
The budget is 30 actions for Local questions and 60--150 for Global ones; Appendix~\ref{app:evaluation} details the budget and the protocol.
\label{sec:protocol}

\subsection{Design Principles}
\label{sec:principles}

\boldheader{The views show the premises, never the answer.}
Each paradigm fixes the premises $\mathcal{P}_q(S)$ that a question depends on, such as object dimensions, clearances, support relations or room connectivity, and an analytical operator $g_q$ that maps them to the answer, possibly after a stated change $\delta$ such as a rotation, a removed support or a closed door:
\begin{equation}
  y^\ast = g_q\big(\mathcal{P}_q(\delta(S))\big),
  \label{eq:answer}
\end{equation}
where $\delta$ is the identity for questions about the current scene.
Acting can bring the premises into view, but no view contains $y^\ast$: the agent must acquire views of the premises, recover them in 3D, combine them, and apply $\delta$ and $g_q$, which is what we call active spatial reasoning beyond local perception.
Since the generator knows every premise and the views that show it, we can also approximate the stage at which each episode fails (\cref{sec:ladder}).

\boldheader{Three dimensions: \dwhere{}, \dwhat{} and \dwhen{}.}
We describe every question by three dimensions (\cref{fig:overview}).
The \dwhere{} dimension concerns where the premises lie: within one room for \textit{Local} questions, or across at least two rooms for \textit{Global} ones, which require integrating premises that no single view holds.
The \dwhat{} dimension concerns what is asked: how entities are arranged for \textit{Configuration} questions, or what an arrangement permits for \textit{Feasibility} questions, which require evaluating an operation that is never performed.
The \dwhen{} dimension concerns when the answer must hold: now for \textit{Current} questions, or after a stated change for \textit{Next} questions, which require simulating a change that never happens.
Crossing the three dimensions gives eight categories of 250 episodes, from C1 (Local, Configuration, Current) to C8 (Global, Feasibility, Next), which adds all three demands.
Appendix~\ref{app:paradigms} defines and illustrates all 40 paradigms, and Appendix~\ref{app:statistics} reports further statistics, such as the number of actions needed to acquire the evidence.

\subsection{Benchmark Construction}
\label{sec:construction}

Each paradigm is compiled into episodes by the six-step pipeline in \cref{fig:benchmark}(b).
Humans design the three dimensions, the eight categories and the 40 paradigms; code then selects an eligible house, computes the answer analytically from the scene geometry, searches for a start view that shows a named object but not the premises that settle the answer, and replays every episode through the evaluation path.
We also inspect 20\% of the episodes of every paradigm by hand, and Appendix~\ref{app:pipeline} details every step.

\section{Evaluating VLM Agents on \bench{}}
\label{sec:analysis}
\label{sec:experiments}

We ask how far VLM agents are from solving \bench{} (\cref{sec:main_results}), whether they fail before or after evidence acquisition (\cref{sec:ladder}), and why the frontier model, which mostly reaches the premises, still fails (\cref{sec:frontier}).

\subsection{Models and Evaluation Setup}
\label{sec:exp_setup}

We evaluate eight general open-weight models from 8B to 122B parameters, InternVL3.5 (8B, 14B)~\cite{wang2025internvl35}, Qwen3.5 (9B, 122B-A10B)~\cite{qwen2026qwen35}, Qwen3.8-27B~\cite{qwen2026qwen38}, Qwen3.6-35B-A3B~\cite{qwen2026qwen36} and Gemma-4 (12B, 31B)~\cite{gemma2026gemma4}; three open models trained for spatial reasoning or grounding, VST-7B-RL~\cite{yang2025vst}, SpatialThinker-7B~\cite{batra2025spatialthinker} and Molmo2-8B~\cite{clark2026molmo2}; and the proprietary GPT-6 Astra~\cite{openai2026gpt6astra} at medium reasoning effort.
All run zero-shot under the protocol of \cref{sec:protocol} with the same prompt; chance is 33.3\%, and significance tests are described in Appendix~\ref{app:evaluation}.

\subsection{How Far Are VLM Agents from Solving \bench{}?}
\label{sec:main_results}

\begin{table}[t]
  \centering
  \caption{\textbf{Accuracy on \bench{} (\%).}
  Below each category: what is asked (Cfg./Fea.) and when the answer must hold (Cur./Nxt.); the best result per column is in bold, and All is the mean over categories.}
  \label{tab:main_results}
  \setlength{\tabcolsep}{1.7pt}
  \renewcommand{\arraystretch}{1.0}
  \scriptsize
  \begin{tabular}{@{}l c cccc cccc@{}}
    \toprule
    & & \multicolumn{4}{c}{\cellcolor{localc}\textbf{Local}} & \multicolumn{4}{c}{\cellcolor{globalc}\textbf{Global}} \\
    \textbf{Model} & \textbf{All} &
    \cellcolor{localc}C1 & \cellcolor{localc}C2 & \cellcolor{localc}C3 & \cellcolor{localc}C4 &
    \cellcolor{globalc}C5 & \cellcolor{globalc}C6 & \cellcolor{globalc}C7 & \cellcolor{globalc}C8 \\[-1pt]
    & &
    \cellcolor{localc}\shortstack{\cattag{Cfg.}\\[-2pt]\cattag{Cur.}} & \cellcolor{localc}\shortstack{\cattag{Fea.}\\[-2pt]\cattag{Cur.}} & \cellcolor{localc}\shortstack{\cattag{Cfg.}\\[-2pt]\cattag{Nxt.}} & \cellcolor{localc}\shortstack{\cattag{Fea.}\\[-2pt]\cattag{Nxt.}} &
    \cellcolor{globalc}\shortstack{\cattag{Cfg.}\\[-2pt]\cattag{Cur.}} & \cellcolor{globalc}\shortstack{\cattag{Fea.}\\[-2pt]\cattag{Cur.}} & \cellcolor{globalc}\shortstack{\cattag{Cfg.}\\[-2pt]\cattag{Nxt.}} & \cellcolor{globalc}\shortstack{\cattag{Fea.}\\[-2pt]\cattag{Nxt.}} \\
    \midrule
    {\color{tagc}Chance} & {\color{tagc}33.3} & {\color{tagc}33.3} & {\color{tagc}33.3} & {\color{tagc}33.3} & {\color{tagc}33.3} & {\color{tagc}33.3} & {\color{tagc}33.3} & {\color{tagc}33.3} & {\color{tagc}33.3} \\
    \midrule
    \multicolumn{10}{@{}l}{\emph{Open-weight, general}} \\
    InternVL3.5-8B    & 32.9 & 31.6 & 30.8 & 36.4 & 32.0 & 31.6 & 29.6 & 32.4 & 38.8 \\
    InternVL3.5-14B   & 34.6 & 37.2 & 31.2 & 34.4 & 34.0 & 36.4 & 35.6 & 33.6 & 34.0 \\
    Qwen3.5-9B        & 35.3 & 28.4 & 33.6 & 34.4 & 38.8 & 36.4 & 37.2 & 33.2 & 40.0 \\
    Qwen3.8-27B       & 35.0 & 22.4 & 38.0 & 28.8 & 36.4 & 34.8 & 41.2 & 36.0 & 42.4 \\
    Qwen3.6-35B-A3B   & 34.6 & 28.8 & 30.4 & 34.0 & 38.4 & 34.0 & 38.8 & 38.8 & 33.6 \\
    Qwen3.5-122B-A10B & 34.4 & 28.0 & 32.8 & 30.0 & 33.2 & 33.6 & 40.8 & \textbf{39.2} & 37.6 \\
    Gemma-4-12B       & 33.8 & 27.2 & 34.8 & 31.2 & 36.0 & 39.2 & 36.4 & 32.4 & 33.2 \\
    Gemma-4-31B       & 33.7 & 28.4 & 34.0 & 29.6 & 36.0 & 33.2 & 35.2 & 35.2 & 38.0 \\
    \midrule
    \multicolumn{10}{@{}l}{\emph{Open-weight, spatially trained}} \\
    VST-7B-RL         & 32.0 & 33.6 & 30.4 & 40.4 & 33.2 & 31.2 & 33.6 & 26.8 & 26.8 \\
    SpatialThinker-7B & 35.1 & 32.4 & 32.8 & 37.2 & 35.6 & 36.4 & 38.8 & 31.2 & 36.0 \\
    Molmo2-8B         & 32.5 & 29.6 & 32.8 & 33.6 & 34.8 & 32.0 & 31.6 & 34.4 & 30.8 \\
    \midrule
    \multicolumn{10}{@{}l}{\emph{Proprietary}} \\
    \rowcolor{propc}
    GPT-6 Astra & \textbf{57.0} & \textbf{66.0} & \textbf{58.0} & \textbf{66.4} & \textbf{62.4} & \textbf{52.4} & \textbf{60.0} & \textbf{39.2} & \textbf{51.2} \\
    \bottomrule
  \end{tabular}
\end{table}

\begin{figure*}[t]
  \centering
  \includegraphics[width=\textwidth]{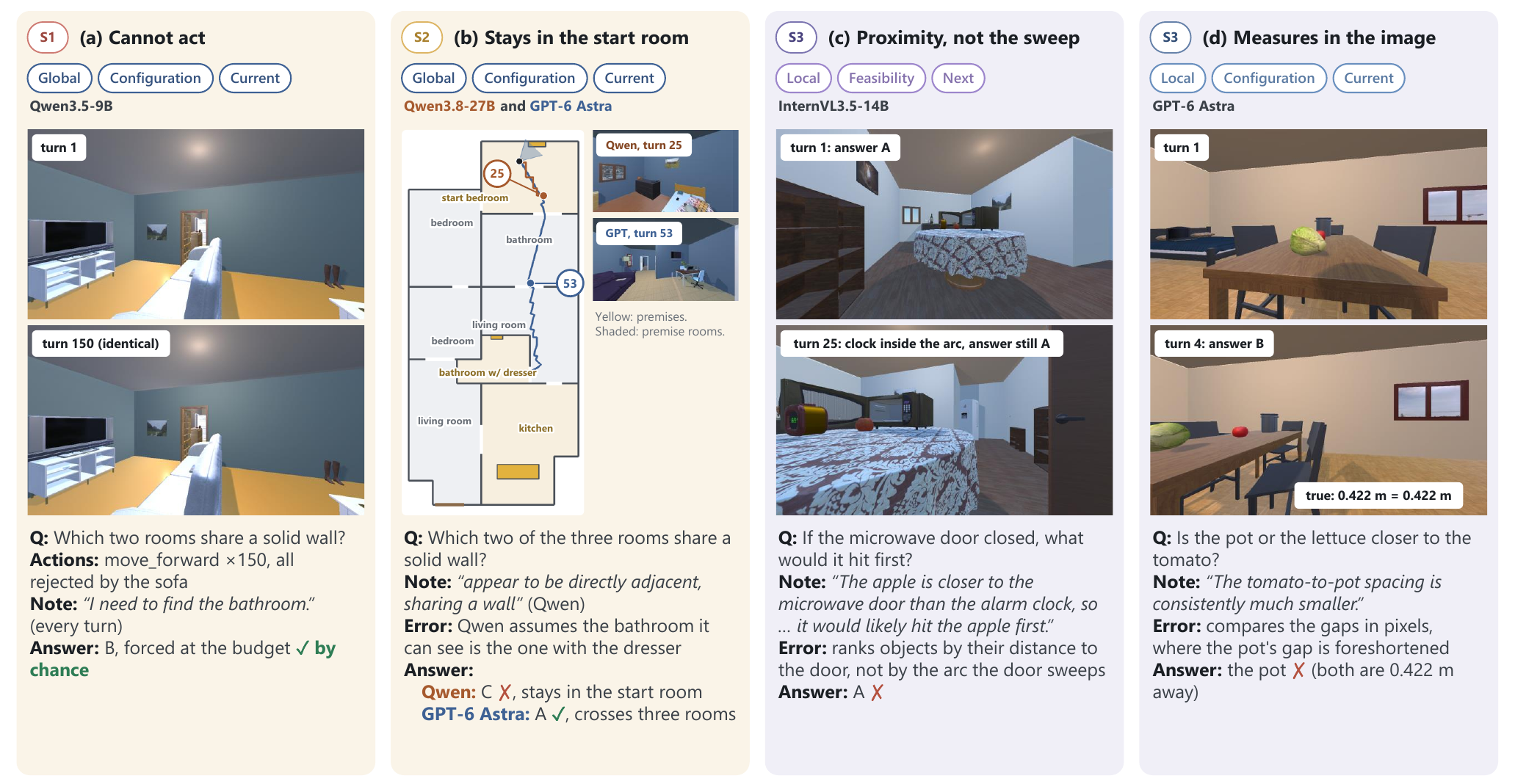}
  \caption{\textbf{Two failures before evidence acquisition and two after it.}
  (a)~Every move is blocked for 150 turns.
  (b)~Qwen3.8-27B assumes that the bathroom it can see is the one with the dresser, while GPT-6 Astra crosses three rooms to find it.
  (c)~The model ranks objects by distance to the door, not by the arc the door sweeps.
  (d)~The frontier model compares the gaps in image pixels rather than in 3D.}
  \label{fig:ladder_cases}
\end{figure*}

\boldheader{Open models perform at chance, regardless of scale or spatial training.}
All eleven open models score between 32.0\% and 35.3\%, near the 33.3\% chance level; none is significantly above chance on Local questions, and only two are significantly above it on Global ones.
Neither scale nor spatial training helps: the Qwen models score 35.3\% at 9B and 34.4\% at 122B parameters, and VST-7B-RL and SpatialThinker-7B, which outperform GPT-4o on CV-Bench~\cite{tong2024cambrian1,yang2025vst} and 3DSRBench~\cite{ma2025threedsrbench,batra2025spatialthinker}, respectively, score 32.0\% and 35.1\% here.

\boldheader{GPT-6 Astra is far ahead of the open models, except in one category.}
It reaches 57.0\%, 21.7 points above the best open model, and leads it in every category by 9 to 29 points except C7 (Global, Configuration, Next), where its 39.2\% is level with the best open model and only 5.9 points above chance.

\boldheader{Of the three dimensions, \dwhere{} costs the frontier model most.}
Averaged over categories, GPT-6 Astra drops from 63.2\% on Local to 50.7\% on Global questions, while the \dwhat{} dimension matters less (56.0\% for Configuration and 57.9\% for Feasibility).
The \dwhen{} dimension costs nothing on Local questions but lowers accuracy on Global ones from 56.2\% for Current to 45.2\% for Next questions; the open models are at chance in every cell.

\begin{takeaway}{Active spatial reasoning beyond local perception is far from solved}
\finding Open models answer at chance regardless of scale or spatial training, while GPT-6 Astra reaches 57.0\%.\par
\insight \emph{Given-view skill does not transfer:} training on views chosen for the model does not teach it to collect its own, so spatial training must also cover acquiring the views.
\end{takeaway}

\subsection{Do Agents Fail Before or After Evidence Acquisition?}
\label{sec:ladder}

Accuracy alone can mislead: a wrong answer may come from an agent that never obtained the premises, or from one that obtained them and still reasoned wrongly.
To tell the two apart, we place every episode on the first of four stages that applies (\cref{tab:ladder,fig:ladder_cases}).
S1 and S2 fail before evidence acquisition, and S3 fails after it:
\textbf{S1, cannot act}: at least 50\% of the agent's navigation actions are rejected, or it repeats a rejected action or submission five times in a row;
\textbf{S2, premises not reached}: on Local questions, no accepted action changes the projection (standing, looking up or down, a lateral step); on Global questions, the agent walks into fewer than 50\% of the premise rooms other than the start room;
\textbf{S3, reached and wrong};
\textbf{S4, reached and right}.
Stages are computed by rule from the simulator's logs, and Appendix~\ref{app:evaluation} details and validates the criteria.

\begin{table}[t]
  \centering
  \caption{\textbf{Most open models fail before evidence acquisition, and those that reach the premises still fail (\% of episodes).}
  Each episode is assigned the first stage that applies: S1 cannot act, S2 premises not reached, S3 reached and wrong, S4 reached and right.}
  \label{tab:ladder}
  \footnotesize
  \setlength{\tabcolsep}{2.6pt}
  \begin{tabular}{l cccc cccc}
    \toprule
    & \multicolumn{4}{c}{\cellcolor{localc}\textbf{Local}} & \multicolumn{4}{c}{\cellcolor{globalc}\textbf{Global}} \\
    Model & S1 & S2 & S3 & S4 & S1 & S2 & S3 & S4 \\
    \midrule
    InternVL3.5-8B    & 69.7 & 11.4 & 11.8 & 7.1  & 68.3 & 30.5 & 0.5  & 0.7  \\
    InternVL3.5-14B   & 20.5 & 25.7 & 34.7 & 19.1 & 13.5 & 84.5 & 1.4  & 0.6  \\
    Qwen3.5-9B        & 82.1 & 17.7 & 0.2  & 0.0  & 80.9 & 18.6 & 0.4  & 0.1  \\
    Qwen3.8-27B       & 23.9 & 20.7 & 37.6 & 17.8 & 6.6  & 84.5 & 5.0  & 3.9  \\
    Qwen3.6-35B-A3B   & 51.6 & 30.1 & 11.8 & 6.5  & 9.5  & 88.6 & 1.3  & 0.6  \\
    Qwen3.5-122B-A10B & 12.5 & 33.5 & 38.0 & 16.0 & 10.5 & 84.7 & 2.3  & 2.5  \\
    Gemma-4-12B       & 0.6  & 55.3 & 29.1 & 15.0 & 0.7  & 96.2 & 1.7  & 1.4  \\
    Gemma-4-31B       & 8.4  & 29.2 & 41.3 & 21.1 & 0.9  & 77.8 & 13.5 & 7.8  \\
    \midrule
    VST-7B-RL         & 92.9 & 6.7  & 0.2  & 0.2  & 82.8 & 17.1 & 0.1  & 0.0  \\
    SpatialThinker-7B & 70.2 & 20.8 & 6.2  & 2.8  & 50.9 & 48.8 & 0.2  & 0.1  \\
    Molmo2-8B         & 69.2 & 24.5 & 4.6  & 1.7  & 69.2 & 30.6 & 0.1  & 0.1  \\
    \midrule
    \rowcolor{propc}
    GPT-6 Astra       & 5.2  & 5.2  & 32.6 & 57.0 & 0.0  & 51.5 & 22.9 & 25.6 \\
    \bottomrule
  \end{tabular}
\end{table}

\boldheader{Before evidence acquisition, five open models cannot act.}
VST-7B-RL, Qwen3.5-9B, Molmo2-8B, InternVL3.5-8B and SpatialThinker-7B end 69--93\% of Local and 51--83\% of Global episodes in S1, because they keep repeating moves that are rejected, which make up 62--74\% of their navigation actions (\cref{fig:ladder_cases}(a)).

\begin{figure}[t]
  \centering
  \includegraphics[width=\columnwidth]{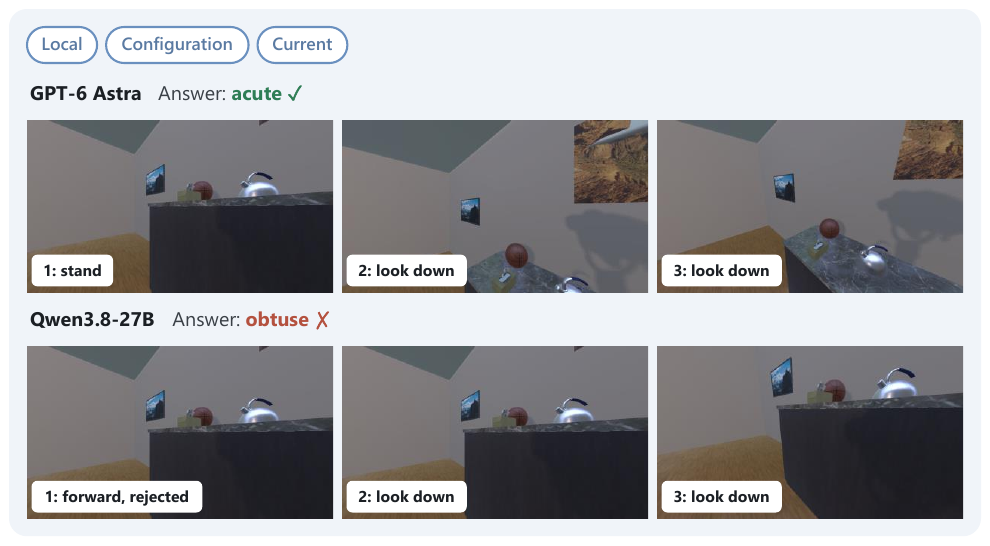}
  \caption{\textbf{Raising the camera from a crouched start} (Local, Configuration, Current).
  GPT-6 Astra stands and looks down at the counter; Qwen3.8-27B tries to move forward, stays low and reads the angle off the image.}
  \label{fig:viewpoint}
\end{figure}

\boldheader{Before evidence acquisition, the other open models rarely reach the premise rooms.}
On Global questions, the open models leave the start room in 0.7--54.7\% of episodes, against 85.5\% for GPT-6 Astra, and in 85.8\% of their Global episodes that end in S2, they never leave it and answer from what it shows (\cref{fig:ladder_cases}(b)).
On Local questions, they rarely make the viewpoint change that the start view requires: from a crouched start, GPT-6 Astra stands up in 44.5\% of episodes and the open models in at most 2.8\% (\cref{fig:viewpoint}).

\boldheader{After evidence acquisition, open models remain at chance.}
Five open models reach the premises in 44--62\% of Local episodes, yet answer only 29.6--35.5\% of those correctly, against 63.6\% for GPT-6 Astra.
Their notes show reasoning, but over the wrong relation: in \cref{fig:ladder_cases}(c), InternVL3.5-14B compares distances to the door instead of tracing the arc the door sweeps.

\begin{takeaway}{Reaching the premises is necessary but not sufficient}
\finding Most open-model episodes fail before evidence acquisition, and open models that reach the premises of Local questions still answer at chance.\par
\insight \emph{Acquisition and interpretation fail separately:} accuracy hides which one failed, so active benchmarks should report the stage at which each failure occurs.
\end{takeaway}

\subsection{Why Does the Frontier Model Fail After Evidence Acquisition?}
\label{sec:frontier}

When it reaches the premises, GPT-6 Astra still answers 36.4\% of Local and 47.3\% of Global episodes wrongly.

\boldheader{On Local questions, it measures relations in the image instead of in 3D.}
C1 asks for a metric relation, such as a distance, an angle or a footprint, in views with perspective distortion, and one wrong option is always the image-plane option: the relation that would hold if it were measured in image pixels rather than in 3D.
67.9\% of GPT-6 Astra's C1 errors pick this image-plane option, against 50\% by chance (\cref{fig:ladder_cases}(d)).
Qwen3.8-27B picks it in 79.7\% of its errors, so the frontier model errs in the same way as a far weaker one: both read the relation off the image instead of measuring it.

\boldheader{On Global questions, it misses premises in unvisited rooms or fails to combine them.}
In 53\% of its Global errors, it enters fewer than 50\% of the premise rooms and answers from part of the premises; in the remaining 47\%, it reaches them and still fails to combine what it has seen.

\boldheader{On Global questions, a stated change brings it close to chance.}
A stated change costs GPT-6 Astra nothing on Local questions but does on Global ones (\cref{sec:main_results}), most of all in C7 (Global, Configuration, Next), where an object slides or rotates and the question asks how it then relates to landmarks in other rooms.
There it scores 39.2\%, close to chance, and its errors show that it struggles both to assemble the premises and to carry the change into their relation (Appendix~\ref{app:analyses}).

\begin{takeaway}{Even the frontier model measures in the image and loses premises on Global questions}
\finding With the premises in view, most of its metric errors pick the image-plane option; on Global questions, it misses premises or fails to combine them.\par
\insight \emph{Image-plane anchoring:} an image reading matches the 3D relation only when the plane of the relation faces the camera, so agents should select such a view before measuring.
\end{takeaway}

\section{Can Agentic Harnesses Close the Gap?}
\label{sec:harness}

\Cref{sec:analysis} locates the failures at two steps: acquiring the evidence, which fails most often on Global questions, and recovering it in 3D once it is acquired.
Agentic harnesses wrap a VLM with components aimed at these steps, namely planning, memory and tools.
We therefore ask whether they close the gap, and if they do not, which component falls short.

\boldheader{Setup.}
VISTA~\cite{han2026vista} keeps an archive of past views that the agent can re-inspect and crop, and a written model of the scene that it can revise.
SpatialClaw~\cite{spatialclaw2026} writes a plan from the start view and then writes code in a persistent kernel that calls depth and segmentation tools and the VLM itself.
We adapt both to \bench{}'s actions, budgets and decoding without benchmark-specific hints, and run them on Qwen3.8-27B, Qwen3.6-35B-A3B and Gemma-4-31B.
Each run is compared with the same backbone without a harness, \ie, under the protocol of \cref{sec:protocol}, on \core{}, a fixed subset of 200 episodes (100 Local and 100 Global) with five per paradigm.

\begin{table}[b]
  \centering
  \caption{\textbf{Neither harness raises accuracy on \core{}, although both spend far more reasoning.}
  Accuracy on all questions per backbone, and on Local, Global and all questions averaged over the three backbones; Reached: share of episodes that reach the premises (S3 or S4), averaged over the backbones; Tokens: median reasoning tokens per episode, pooled over the backbones, in thousands.}
  \label{tab:harness}
  \scriptsize
  \setlength{\tabcolsep}{1.9pt}
  \begin{tabular}{@{}l ccc ccc cc@{}}
    \toprule
    & \multicolumn{6}{c}{Accuracy (\%)} & \multicolumn{2}{c}{Process} \\
    \cmidrule(lr){2-7}\cmidrule(l){8-9}
    & \multicolumn{3}{c}{Per backbone} & \multicolumn{3}{c}{Mean of three} & Reached & Tokens \\
    \cmidrule(lr){2-4}\cmidrule(lr){5-7}
    Agent & Qwen3.8 & Qwen3.6 & Gemma-4 & \cellcolor{localc}Local & \cellcolor{globalc}Global & All & (\%) & (k) \\
    \midrule
    No harness  & 34.0 & 37.0 & 33.0 & 33.0 & 36.3 & 34.7 & 28.5 & 2.1 \\
    VISTA       & 34.0 & 32.0 & 37.0 & 31.3 & 37.3 & 34.3 & 36.5 & 4.3 \\
    SpatialClaw & 36.0 & 37.0 & 33.0 & 38.3 & 32.3 & 35.3 & 32.0 & 8.8 \\
    \bottomrule
  \end{tabular}
\end{table}

\boldheader{Neither harness raises accuracy.}
Averaged over the three backbones, the agents answer 34.7\% of \core{} correctly without a harness, 34.3\% with VISTA and 35.3\% with SpatialClaw, and no paired difference is significant (\cref{tab:harness}).
They use 2.1 and 4.2 times the median reasoning tokens per episode.

\begin{figure}[t]
  \centering
  \includegraphics[width=\columnwidth]{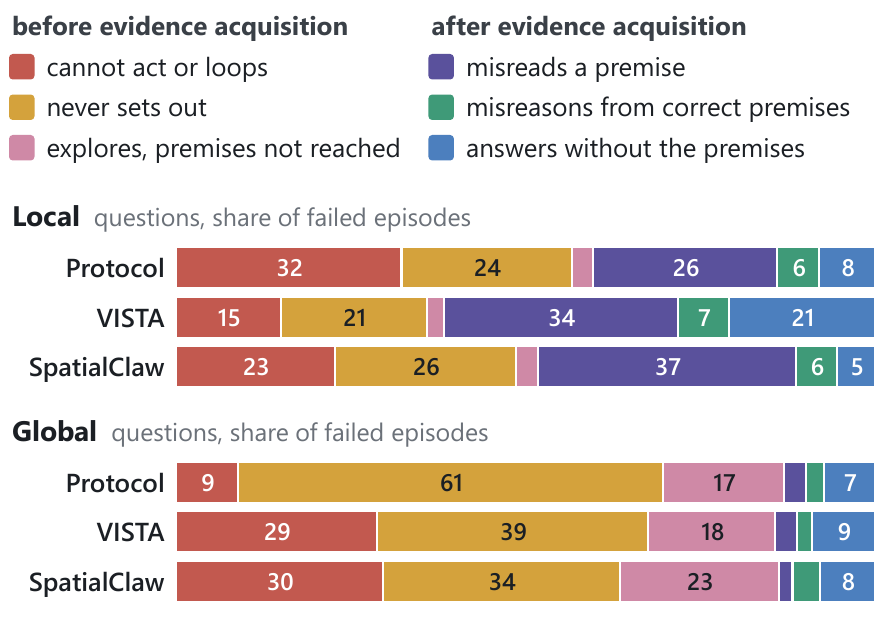}
  \caption{\textbf{With either harness, most Global failures still occur before evidence acquisition.}
  Share of failed \core{} episodes (\%) in each failure mode, pooled over three backbones; each failed episode gets the first mode that applies (Appendix~\ref{app:harness}).}
  \label{fig:harness}
\end{figure}

\boldheader{Plans are sound, but the agent does not carry them out.}
With either harness, 86--87\% of Global failures still occur before the premises are reached, in stage S1 or S2 of \cref{tab:ladder} (\cref{fig:harness}).
The planner is not the weak part: SpatialClaw's plans name every premise room and call for leaving the start room in 44--91\% of Global episodes, yet the agent stops before entering them in 43--87\% of episodes, and Gemma-4-31B, the best planner, leaves the start room in only 27\% of the episodes in which its plan is sound.
Both harnesses also shift Global failures from agents that never set out (61\% to 34--39\%) to agents that cannot act or loop (9\% to 29--30\%), which repeat moves that the environment has rejected (Appendix~\ref{app:harness}).
This \emph{weak plan-action coupling} calls for closed-loop execution, which tracks the plan as room subgoals and records the moves that were rejected.

\boldheader{The memory records views, not premises.}
VISTA's memory keeps past views and a written scene model, but neither tracks which premises the question needs or where they lie.
Gemma-4-31B, which uses the memory most, writes a scene model in 82\% of Global episodes but updates it after only 32\% of the rooms it then enters, and the agents re-inspect past views in only 20--43\% of episodes (Appendix~\ref{app:harness}).
VISTA thus spends its whole budget in the median episode yet reaches the premises of only 14.7\% of Global episodes, and on the episodes that reach them, its accuracy falls on every backbone, by 5.1 to 10.3 points.
Storing every view is therefore not enough: this \emph{unindexed memory} calls for a memory indexed by the premises, which stores each premise with its 3D position and the view that shows it and is retrieved by premise name when the question needs it.

\boldheader{Tools measure, but often not the premise.}
Once the premises are reached, misreading\footnote{We label these failures with an LLM-as-a-judge and report its agreement with human labels in Appendix~\ref{app:harness}.} remains the main failure: on Local questions, a misread premise underlies 54\% of VISTA's and 76\% of SpatialClaw's reached-and-failed episodes, against 65\% without a harness, typically through an image-plane impression such as ``the angle looks like about 45 degrees'' (Appendix~\ref{app:harness}).
SpatialClaw's depth and segmentation tools raise its Local accuracy by 1 to 9 points, though not significantly, but they often measure a region other than the premise, such as the room behind a doorway instead of the opening itself, and the agent then falls back to typical sizes, a failure we call \emph{unbound measurement}.
Image-plane anchoring thus persists with depth tools, and neither harness moves the agent to a better view: it stands up in only 1.5--3.0\% of crouched starts, against 44.5\% for GPT-6 Astra.
This anchoring calls for view selection before measurement, which seeks views in which distances and angles are not distorted by perspective.

\boldheader{Where the harnesses help.}
VISTA lowers the share of Local failures in which the agent cannot act from 31\% to 11\%, and on Local episodes whose premises SpatialClaw reaches but the agent without a harness does not, SpatialClaw answers 38.1\% correctly, against 27.0\% without a harness.
Each gain is offset by losses elsewhere (\cref{fig:harness}), so neither raises overall accuracy.

\begin{takeaway}{Harnesses fall short at acting, remembering and measuring}
\finding Plans name the premise rooms but are rarely carried out, memory does not track the premises, and tools often measure another region.\par
\insight \emph{Weak plan-action coupling:} plans must be executed in closed loop, tracking room subgoals and the moves that were rejected.\par
\insight \emph{Unindexed memory:} memory should index the premises, with their 3D positions and the views that show them, so that the agent can retrieve them when the question needs them.\par
\insight \emph{Unbound measurement:} a measurement helps only when it is taken of the premise itself; otherwise agents discard it for typical sizes.
\end{takeaway}

\section{Conclusion and Limitations}
\label{sec:conclusion}

We introduce \bench{} for active spatial reasoning beyond local perception and find that open models mostly fail to acquire the evidence, while agents that acquire it, even the frontier model and harnesses, still misread it in 3D.
Fixing these failures calls for closed-loop execution, memories indexed by the premises, and view selection that avoids perspective distortion of distances and angles.
\bench{} is untested in real homes, and its AI2-THOR renders may differ from real images in texture, lighting and sensor noise.

\section*{Impact Statement}
\bench{} provides the community with a controlled way to study where active spatial reasoning fails, separating evidence acquisition, spatial interpretation, memory and reasoning.

\section*{LLM Usage Statement}
We certify the use of AI to aid in the editing and polishing of this manuscript. All AI-assisted content shown in this manuscript has been reviewed and verified by the authors. We take responsibility for the final content of this work, including text, claims or artifacts produced with the aid of AI.

\section*{Acknowledgments}
This research is based upon work supported by DARPA ITM Program No. FA8650-23-C-7316, the Office of the Director of National Intelligence (ODNI), Intelligence Advanced Research Projects Activity (IARPA), via 560000C260018, CapitalOne-Illinois Center for Generative AI Safety, Knowledge Systems, and Cybersecurity (ASKS), Amazon-Illinois Center on AI for Interactive Conversational Experiences (AICE). The views and conclusions contained herein are those of the authors and should not be interpreted as necessarily representing the official policies, either expressed or implied, of DARPA, IARPA, ODNI, DARPA, or the U.S. Government. The U.S. Government is authorized to reproduce and distribute reprints for governmental purposes notwithstanding any copyright annotation therein. This research used the Delta and DeltaAI advanced computing and data resources, which are supported by the National Science Foundation (award OAC 2320345 and award OAC 2005572) and the State of Illinois. Delta and DeltaAI are joint efforts of the University of Illinois Urbana-Champaign and its National Center for Supercomputing Applications.

{
    \small
    \bibliographystyle{ieeenat_fullname}
    \bibliography{sections/09_references}
}

\clearpage
\raggedbottom
\setcounter{figure}{0}
\setcounter{table}{0}
\setcounter{equation}{0}
\renewcommand{\thefigure}{\Alph{figure}}
\renewcommand{\thetable}{\Alph{table}}
\renewcommand{\theequation}{\Alph{equation}}
\maketitlesupplementary
\appendix

\section*{Contents}
\begingroup
\setlength{\parindent}{0pt}
\newcommand{\appentry}[2]{\hyperref[#1]{\makebox[1.6em][l]{\ref*{#1}}#2}\dotfill\pageref*{#1}\par}
\newcommand{\appsub}[2]{\hspace*{1.6em}\hyperref[#1]{#2}\dotfill\pageref*{#1}\par}
\appentry{app:llm}{Additional LLM Usage Statement}
\appentry{app:limitations}{Limitations}
\appentry{app:impact}{Broader Impact and Release}
\appentry{app:pipeline}{Construction Pipeline}
\appsub{app:statistics}{Statistics}
\appentry{app:paradigms}{Task Paradigms}
\appsub{sec:app_c1}{C1: Local, Geometric Configuration, Current}
\appsub{sec:app_c2}{C2: Local, Spatial Feasibility, Current}
\appsub{sec:app_c3}{C3: Local, Geometric Configuration, Next}
\appsub{sec:app_c4}{C4: Local, Spatial Feasibility, Next}
\appsub{sec:app_c5}{C5: Global, Geometric Configuration, Current}
\appsub{sec:app_c6}{C6: Global, Spatial Feasibility, Current}
\appsub{sec:app_c7}{C7: Global, Geometric Configuration, Next}
\appsub{sec:app_c8}{C8: Global, Spatial Feasibility, Next}
\appentry{app:evaluation}{Evaluation Details}
\appentry{app:analyses}{Additional Analyses}
\appentry{app:harness}{Agentic Harnesses}
\endgroup

\section{Additional LLM Usage Statement}
\label{app:llm}
In addition to the editing support stated in the main paper, this work uses an LLM as a research tool.
Gemma-4-31B, at temperature 0 with fixed rubrics, labels the failure modes of reached-and-wrong agent episodes from the agents' notes and rates SpatialClaw's plans and VISTA's memory files (Appendix~\ref{app:harness}).
Its rubric is calibrated on a subset of episodes before the others are read, and its failure-mode labels agree with human labels in 84\% of 100 episodes.

\section{Limitations}
\label{app:limitations}

\boldheader{Simulated houses.}
\bench{} is built in procedurally generated ProcTHOR houses rendered by AI2-THOR, whose views differ from real camera images in texture, lighting and fine detail.

\boldheader{Multiple-choice questions.}
We evaluate in a multiple-choice setting with three options per question and no open-ended questions, but our analysis does not rest on accuracy alone: it compares each model with an independence baseline that keeps its own answer preferences (\cref{eq:independence}) and traces each failure to the stage it reaches and the error it makes (\cref{sec:ladder,sec:harness}).

\boldheader{No robot or sensor noise.}
Every action either succeeds exactly or is rejected, and every view is a noise-free RGB render, so the agent faces no actuation error, odometry drift or sensor noise.
The failures we report therefore arise even without these sources of error.

\section{Broader Impact and Release}
\label{app:impact}
\bench{} is a diagnostic benchmark: by locating where embodied agents fail, before or after they acquire the evidence, it gives concrete targets for agents that must reason about spaces they cannot see at once, such as household assistants.
Agents that answer confidently from misread premises could cause harm if they were deployed, and the benchmark makes this failure measurable before deployment.
The benchmark itself carries little risk of misuse.
It is built entirely in procedurally generated houses, so it contains no images of real people or private homes, and no human subjects took part in its construction.
The models we evaluate are used through their public weights or a commercial interface under their licenses.

\boldheader{Release.}
Upon publication, all data of \bench{} and the full code of its construction pipeline will be publicly available.

\section{Construction Pipeline}
\label{app:pipeline}

\begin{figure*}[t]
  \centering
  \includegraphics[width=\textwidth]{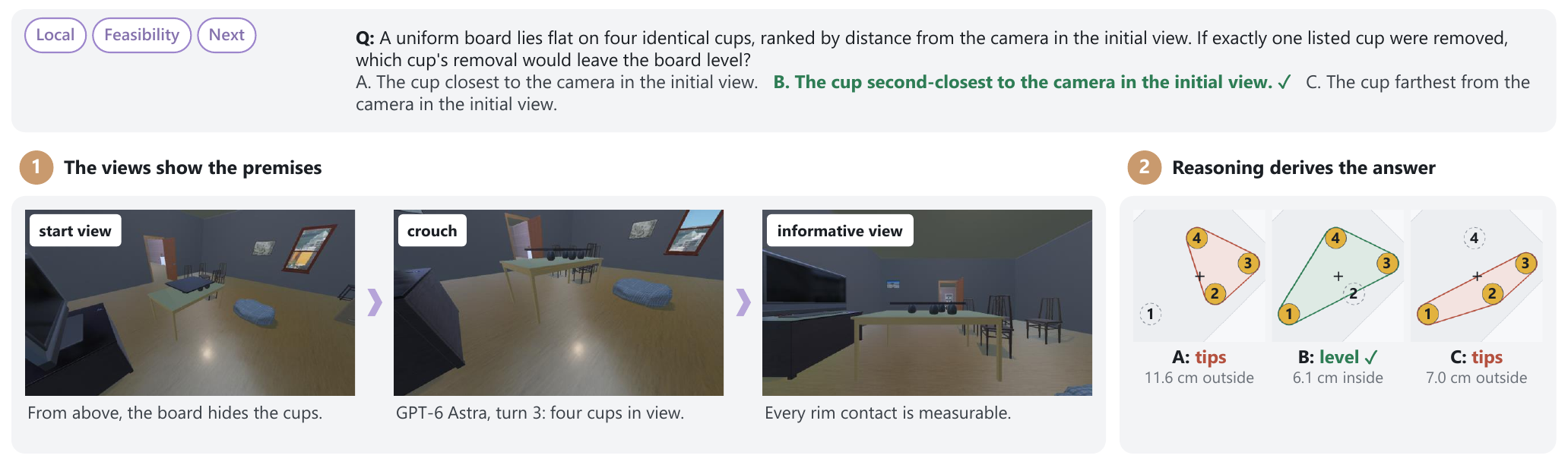}
  \caption{\textbf{The views of an episode show premises, and reasoning derives the answer.}
  Local, Feasibility, Next: the agent must decide which cup can be removed while the board stays level.
  It cannot see the cups from its start view, so it must crouch and move until every contact can be measured, and then derive the answer from the contacts and the board's center.
  The support plans on the right are computed from the scene for illustration; the agent sees only the views.}
  \label{fig:episode}
\end{figure*}

\begin{figure*}[t]
  \centering
  \includegraphics[width=\textwidth]{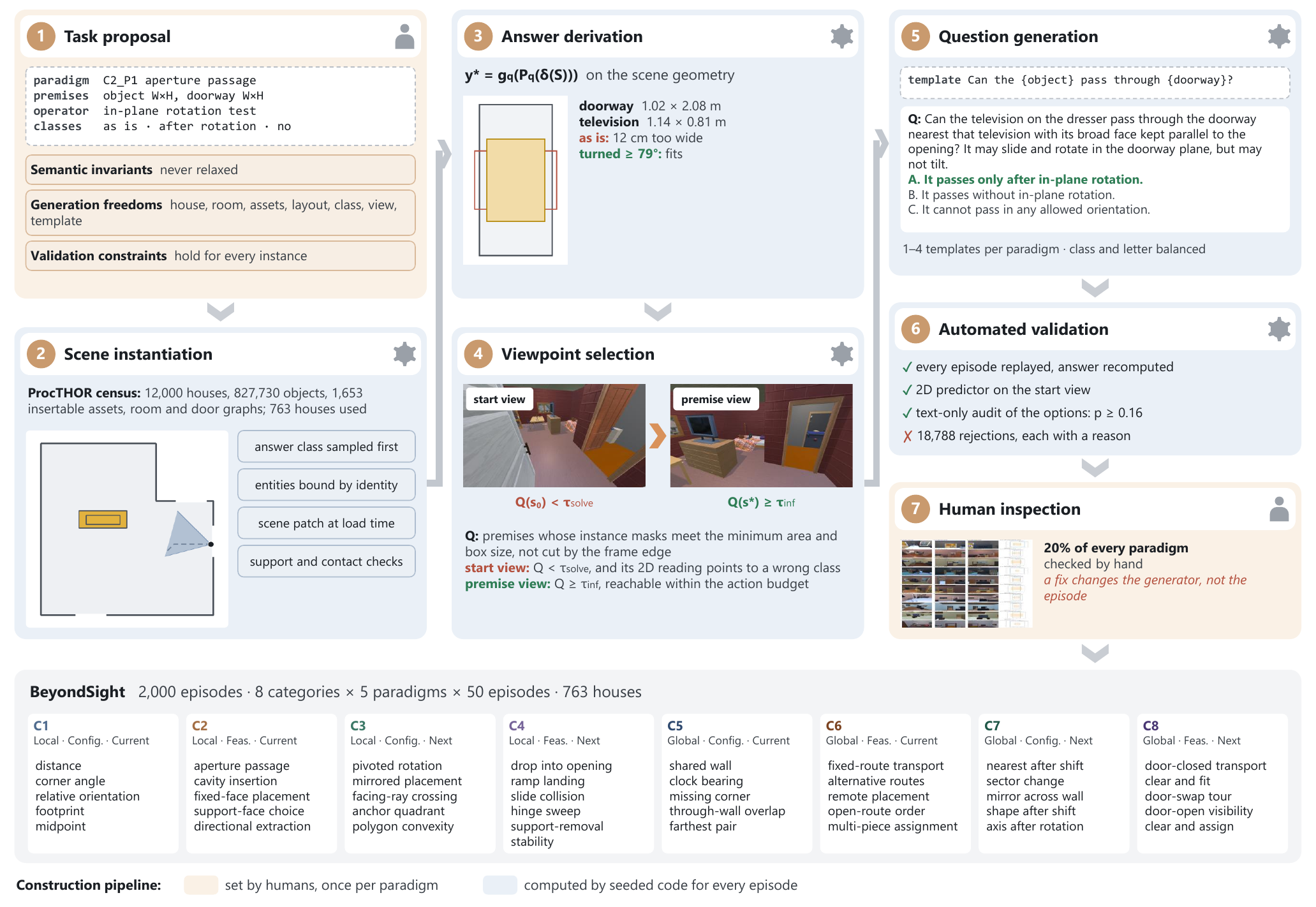}
  \caption{\textbf{Every episode is generated from a task proposal and accepted only after automated gates.}
  The pipeline follows one Local episode (C2\_P1, aperture passage) from its task proposal to its question: humans set the orange steps once per paradigm, and seeded code runs the blue steps for every episode.
  The plan and the overlays are private construction annotations and are never shown to the agent.
  The band at the bottom lists the resulting benchmark: the eight categories and the five paradigms of each.}
  \label{fig:pipeline}
\end{figure*}

\Cref{fig:episode} follows one episode from its start view to the analytic answer, and \cref{fig:pipeline} follows another through the seven steps of the detailed pipeline, where human inspection is shown separately.

\paragraph{Task proposals.}
Each paradigm is designed by hand as a task proposal that fixes the premises, the operator $g_q$ and the answer classes, together with three kinds of constraint: semantic invariants define the task and are never relaxed; generation freedoms vary for diversity (house, room, assets, layout, answer class, start view and template); and validation constraints must hold for every instance.

\paragraph{Scenes and entities.}
An offline census parses all 12{,}000 houses into room polygons, walls, doors, a door graph and an inventory of 827{,}730 objects, and yields a pool of eligible houses for each paradigm; alternative routes, for instance, need a cycle in the door graph.
Seeded code samples the answer class first, so that the layout cannot leak it, and binds the named entities by stable identifiers.
Named entities are objects already in the house or assets inserted from a 1{,}653-asset library through the scene patch, and after loading, validators check support, contact and penetration.

\paragraph{Answers.}
The answer is computed from the scene geometry by metric computation, configuration-space tests, graph search or ray casting, and a candidate whose answer lies within a guard band of a class boundary is rejected rather than relabeled.

\paragraph{Viewpoints.}
Candidate start poses are sampled over reachable positions, headings, camera pitches and postures and rendered with instance segmentation.
Each view is scored by the paradigm's evidence score $Q$, computed from the premises' instance masks: a premise counts only if its mask meets the paradigm's minimum pixel area and box size and is not cut off by the frame edge.
A start view must show a named object while its score stays below the solve threshold, $Q(s_0) < \tau_{\text{solve}}$, so that its premises cannot settle the answer and a 2D reading of it points to a wrong class; on Global questions, no single view may show all premises.
At least one view must reach the informative threshold, $Q(s^\ast) \ge \tau_{\text{inf}}$, along a sequence of the agent's own actions on the 0.25\,m reachable grid that fits within the budget.

\begin{figure*}[t]
  \centering
  \includegraphics[width=\textwidth]{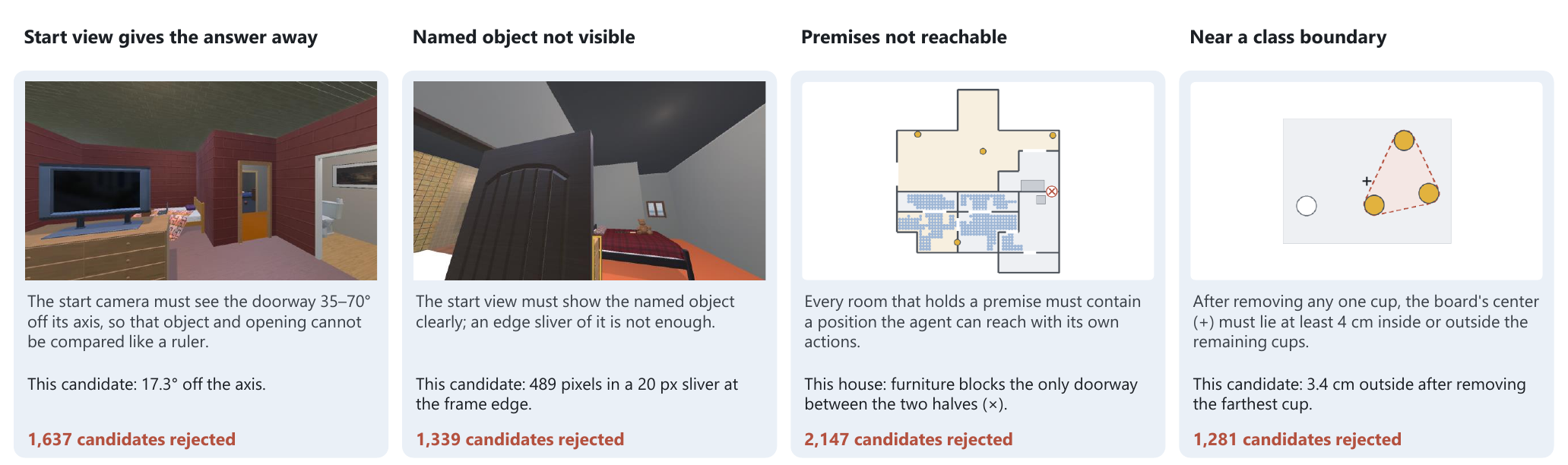}
  \caption{\textbf{The four most frequent gates, each with a candidate it rejected.}
  Counts are the rejections logged across the final generation runs.
  The highlighted sliver, the reachability map and the support plan are construction annotations and are never shown to the agent.}
  \label{fig:gates}
\end{figure*}

\paragraph{Gates.}
Each gate is a fixed rule applied by code, and a candidate that fails a gate is rejected and logged with the name of that gate.
Across the final generation runs, the six validation gates logged 6{,}747 rejections: 2{,}147 because a premise region was unreachable, 1{,}637 because the start view already settled the answer, 1{,}339 because the named object was not visible in any candidate start view, 1{,}281 because an answer margin fell inside the guard band of a class boundary, 297 because no informative view existed, and 46 because the replay did not reproduce the episode.
\Cref{fig:gates} shows a candidate rejected by each of the four most frequent gates.

\paragraph{Questions and validation.}
Humans write one to four templates per paradigm, and seeded code fills them so that every reference resolves to exactly one entity or room, with answer classes and option letters balanced.
Every episode is replayed through the evaluation path, and a text-only audit finds no learnable cue in the options: fixed rules such as picking the longest option, and a classifier trained on the option text alone, do no better than a label-permutation baseline for any paradigm (permutation test, $p \ge 0.16$).
We also inspect 20\% of the episodes of every paradigm by hand and fix any problem in the generator, so that each fix applies to the whole paradigm.

\begin{figure*}[t]
  \centering
  \includegraphics[width=\textwidth]{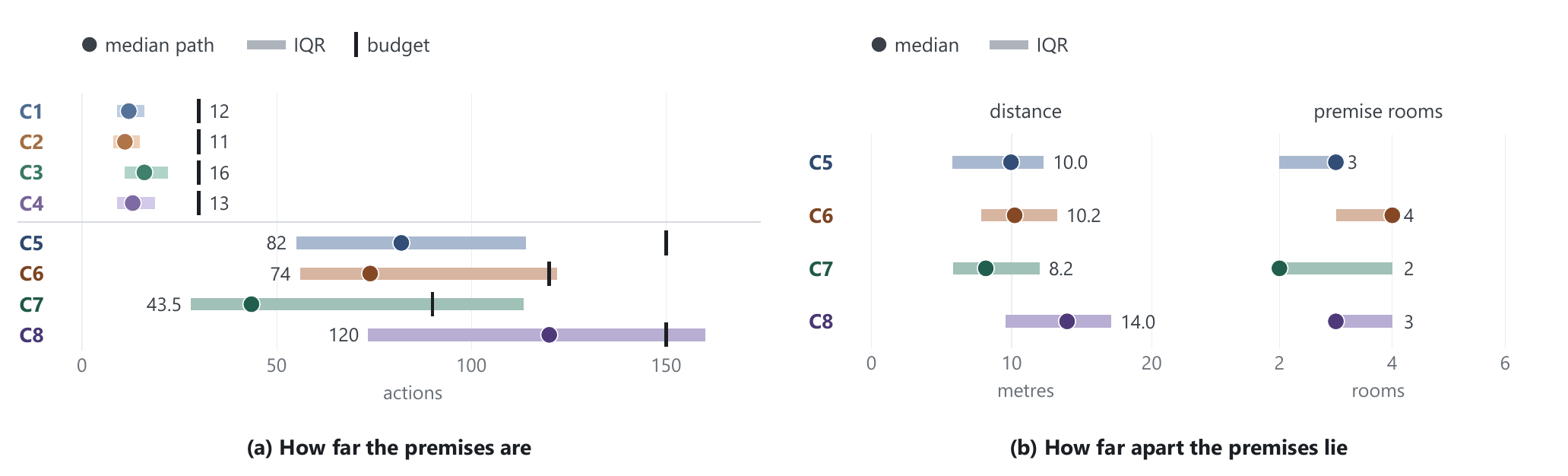}
  \caption{\textbf{The premises lie well within the budget but beyond the start view.}
  (a)~Length of the known-map shortest path through every informative view (median and interquartile range, IQR) against the budget.
  (b)~Global episodes only: distance between the two farthest premises and number of rooms that hold premises (median and IQR).}
  \label{fig:app_statistics}
\end{figure*}

\paragraph{Statistics.}
\label{app:statistics}
The 2{,}000 episodes are set in 763 houses, 474 for Local and 467 for Global questions, of which 178 serve both.
The correct letters are A in 676, B in 681 and C in 643 episodes.
67.2\% of Local episodes start crouched, so the informative view often requires standing up or looking down, and every Global episode has one premise in the start room and the others in at least one further room.
\Cref{fig:app_statistics} shows how far each category's premises lie from the start view.

\section{Task Paradigms}
\label{app:paradigms}

\begin{figure*}[t]
  \centering
  \includegraphics[width=\textwidth]{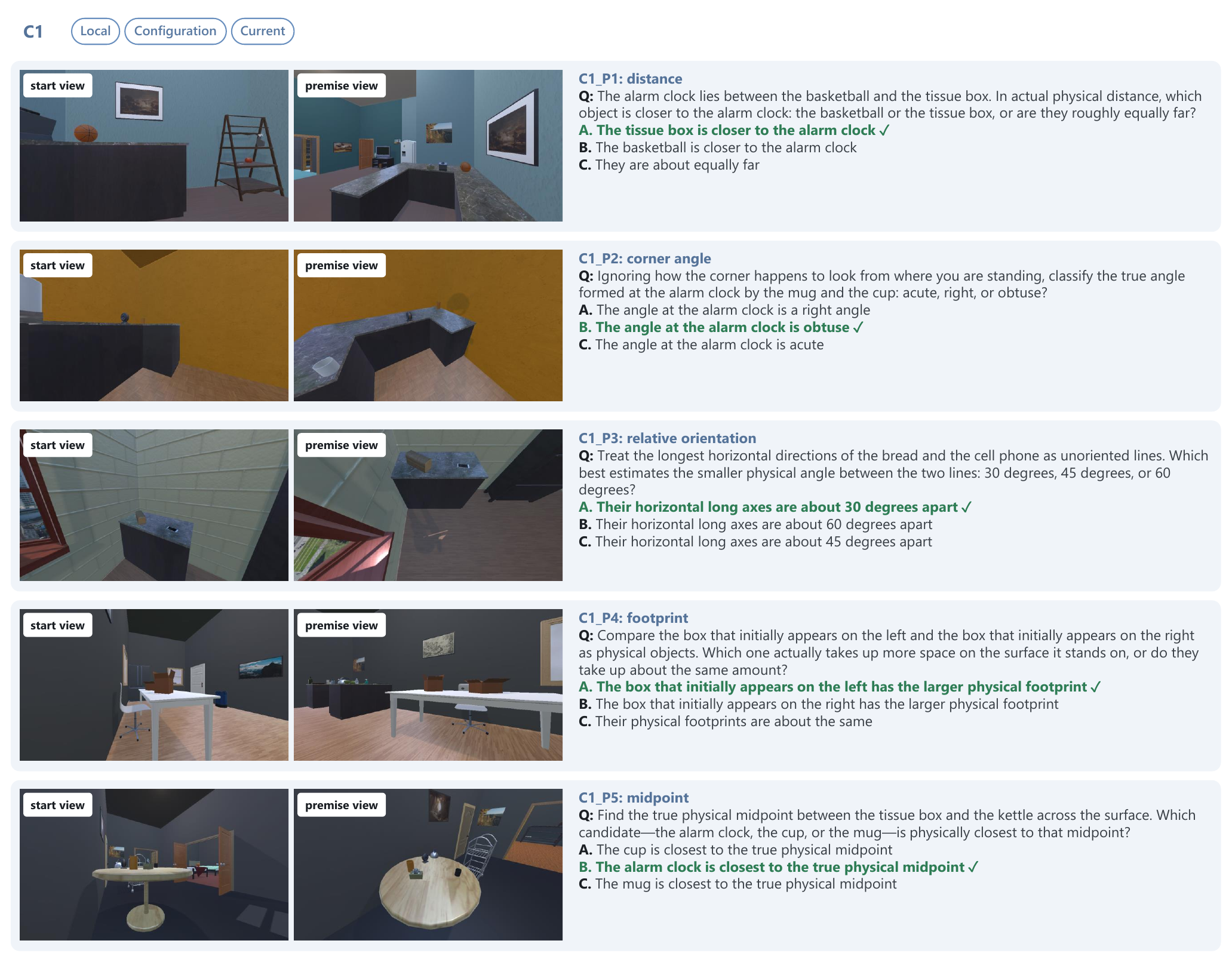}
  \caption{\textbf{One episode of each C1 paradigm} (Local, Configuration, Current).
  Each row shows the raw start view, a view that shows the premises, and the question as asked, with the correct option in green.}
  \label{fig:par_c1}
\end{figure*}

\begin{figure*}[t]
  \centering
  \includegraphics[width=\textwidth]{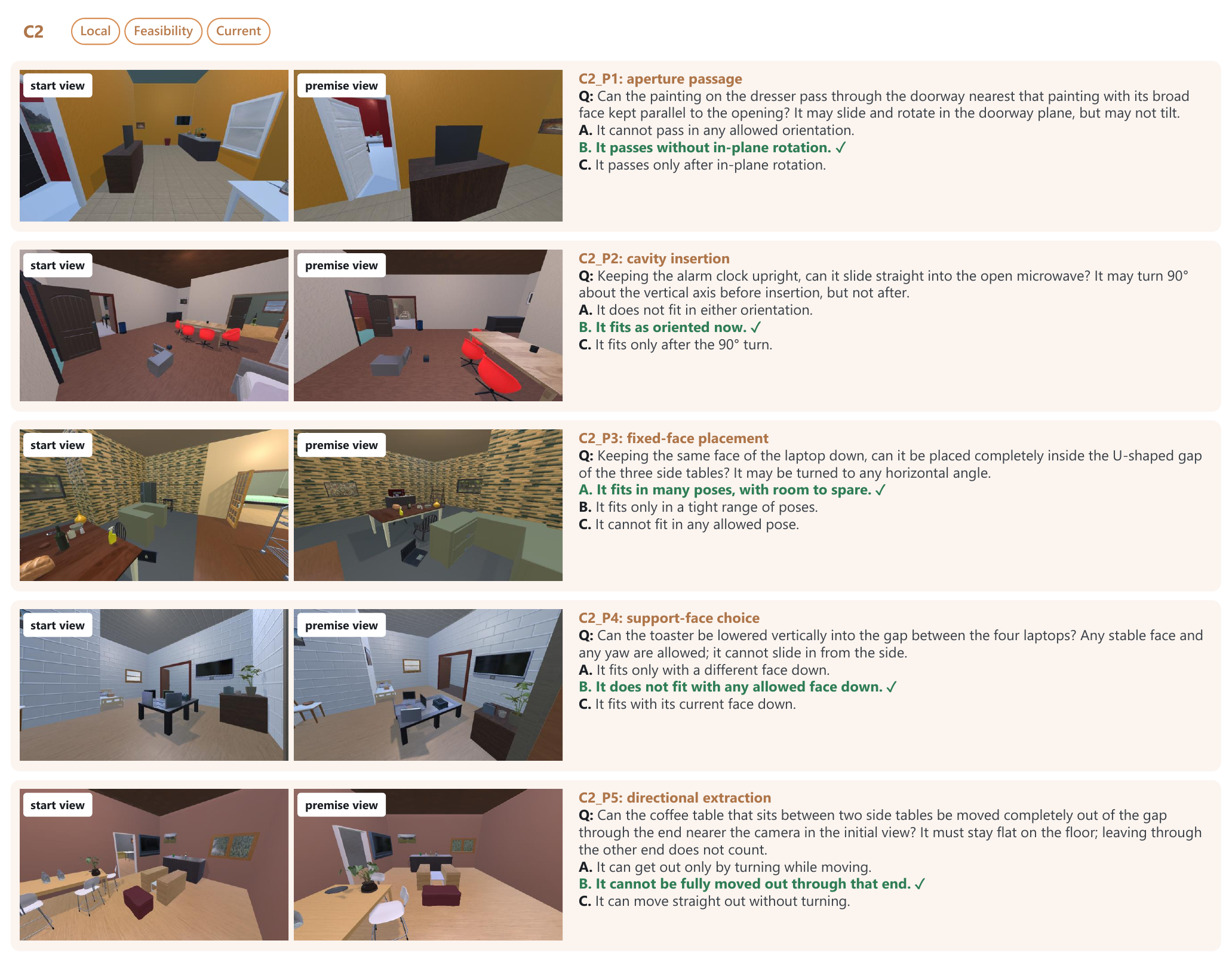}
  \caption{\textbf{One episode of each C2 paradigm} (Local, Feasibility, Current), shown as in \cref{fig:par_c1}.}
  \label{fig:par_c2}
\end{figure*}

\begin{figure*}[t]
  \centering
  \includegraphics[width=\textwidth]{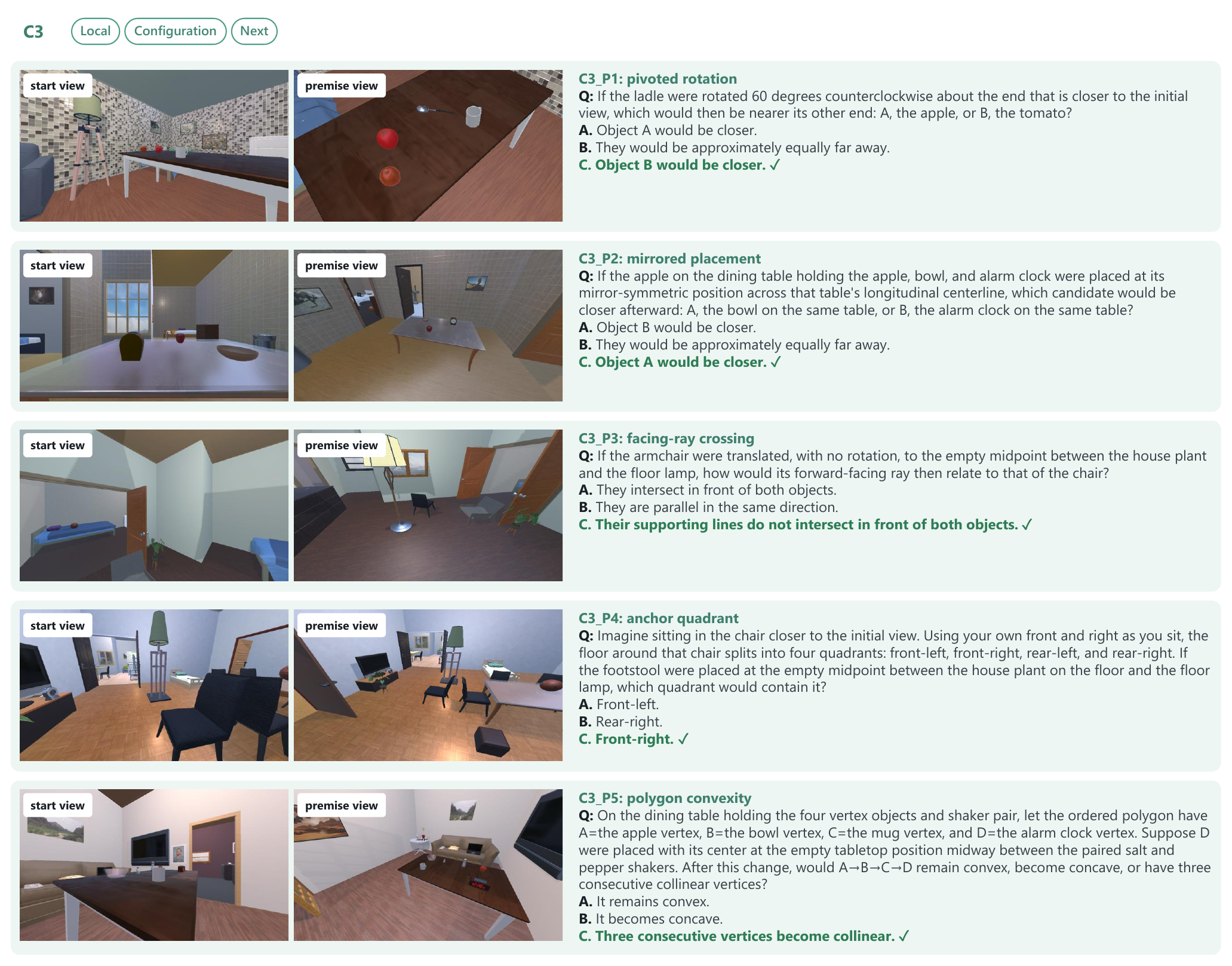}
  \caption{\textbf{One episode of each C3 paradigm} (Local, Configuration, Next), shown as in \cref{fig:par_c1}.}
  \label{fig:par_c3}
\end{figure*}

\begin{figure*}[t]
  \centering
  \includegraphics[width=\textwidth]{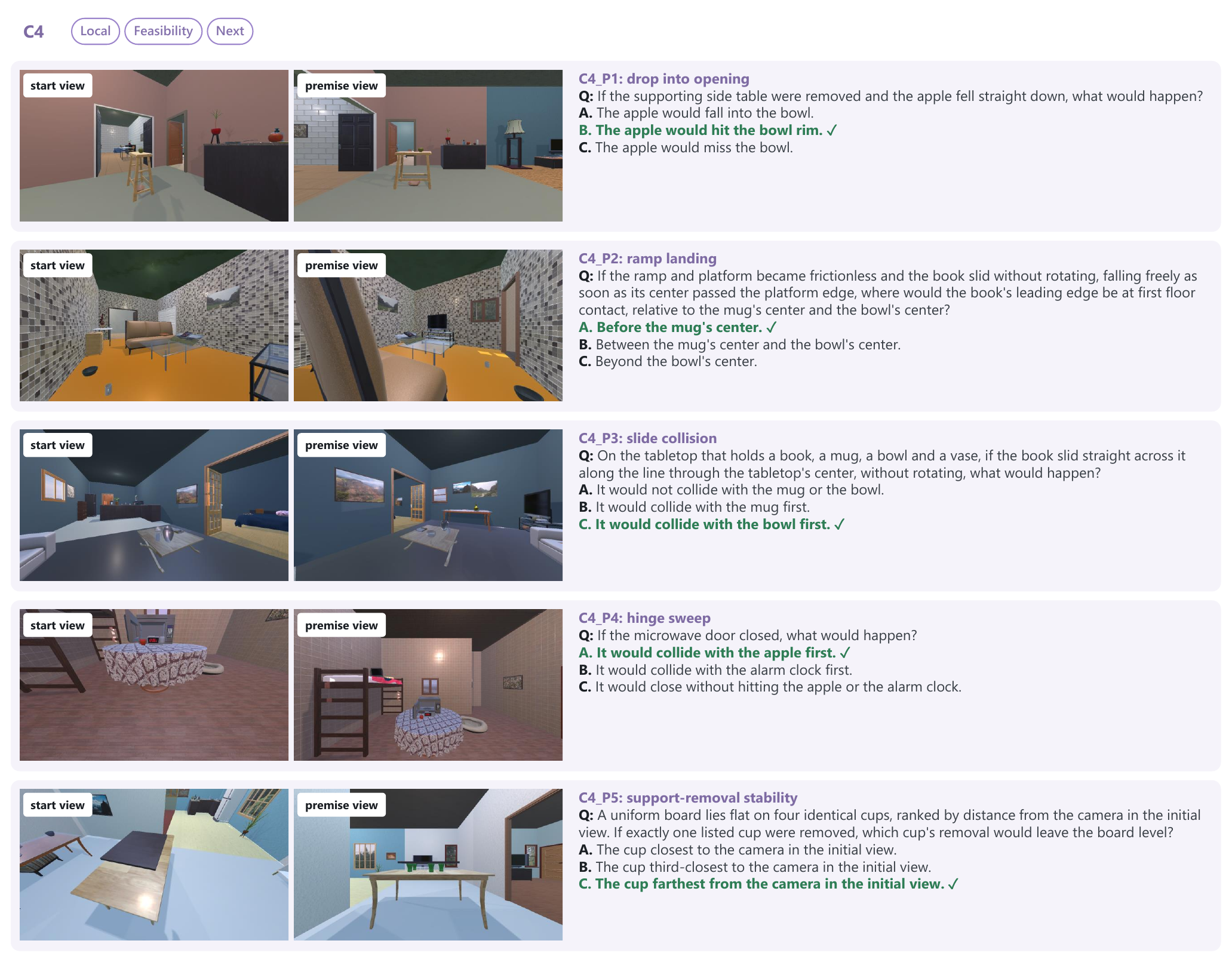}
  \caption{\textbf{One episode of each C4 paradigm} (Local, Feasibility, Next), shown as in \cref{fig:par_c1}.}
  \label{fig:par_c4}
\end{figure*}

\begin{figure*}[t]
  \centering
  \includegraphics[width=\textwidth]{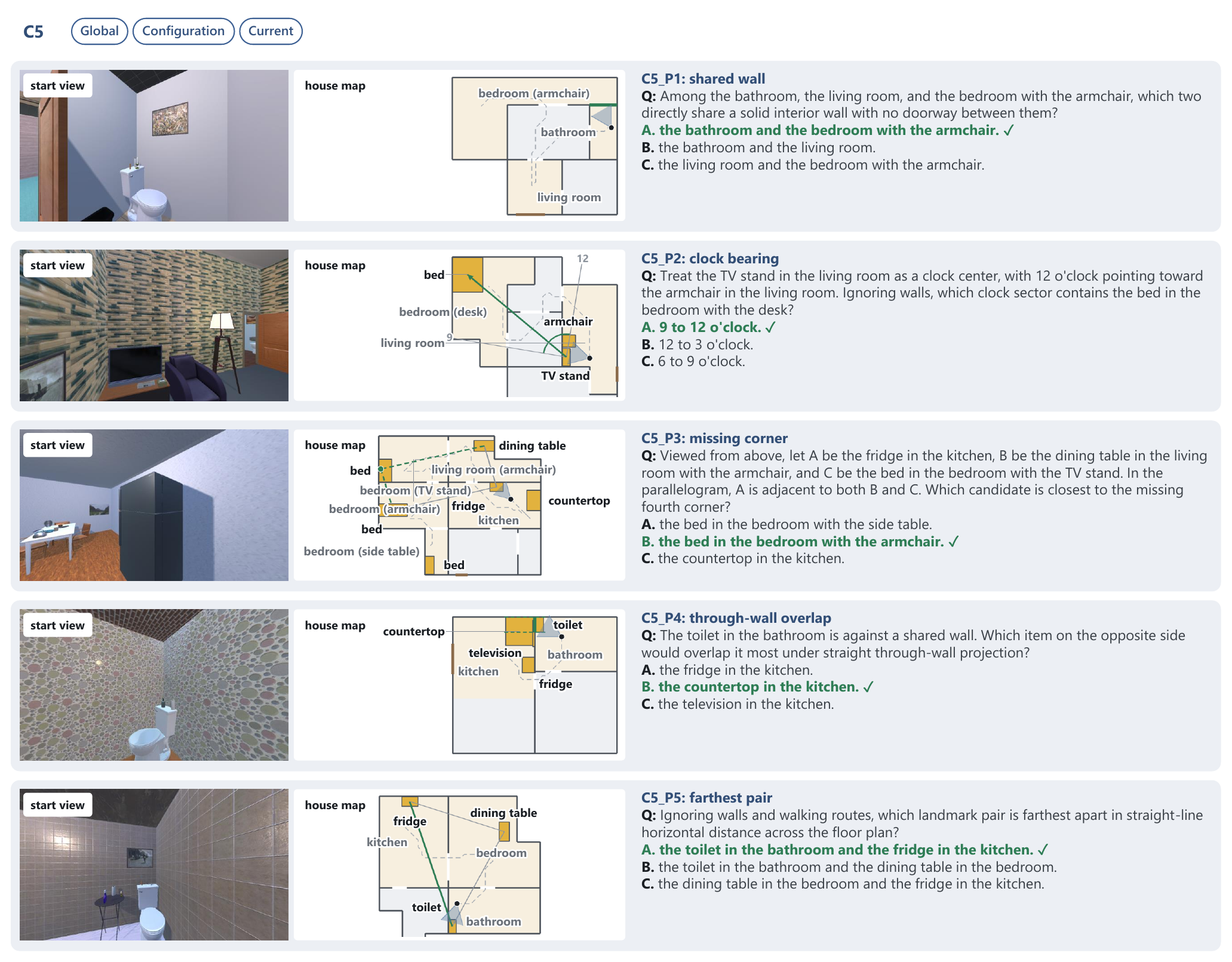}
  \caption{\textbf{One episode of each C5 paradigm} (Global, Configuration, Current).
  Each row shows the raw start view; the house map, with the rooms that the question names shaded, the objects it names in yellow, the start pose with its view cone and the shortest walk through the informative views dashed; and the question as asked, with the correct option in green.
  On the map, green marks the geometry that gives the answer, blue the stated change, gray the reference lines and other options, and red what blocks.}
  \label{fig:par_c5}
\end{figure*}

\begin{figure*}[t]
  \centering
  \includegraphics[width=\textwidth]{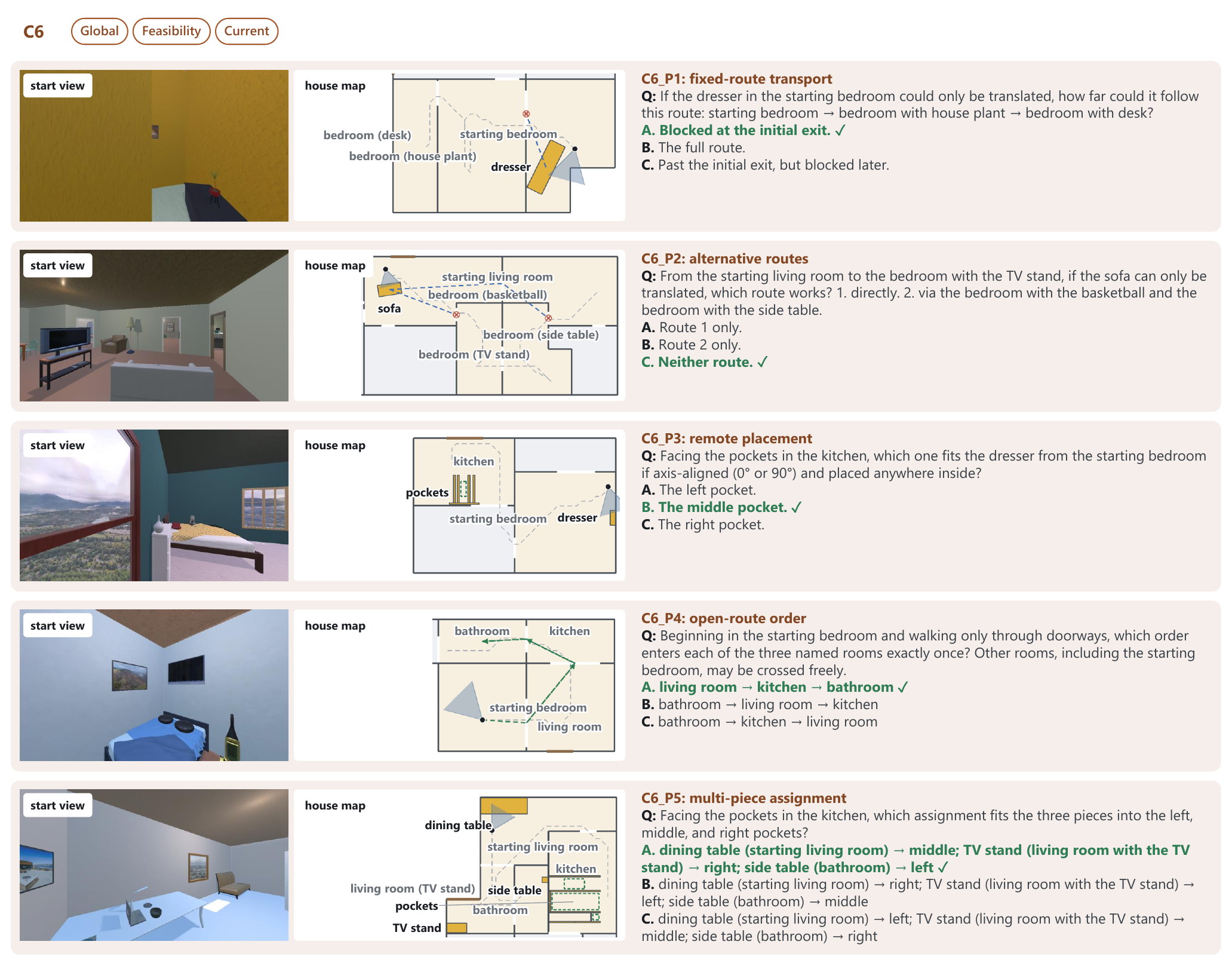}
  \caption{\textbf{One episode of each C6 paradigm} (Global, Feasibility, Current), shown as in \cref{fig:par_c5}.}
  \label{fig:par_c6}
\end{figure*}

\begin{figure*}[t]
  \centering
  \includegraphics[width=\textwidth]{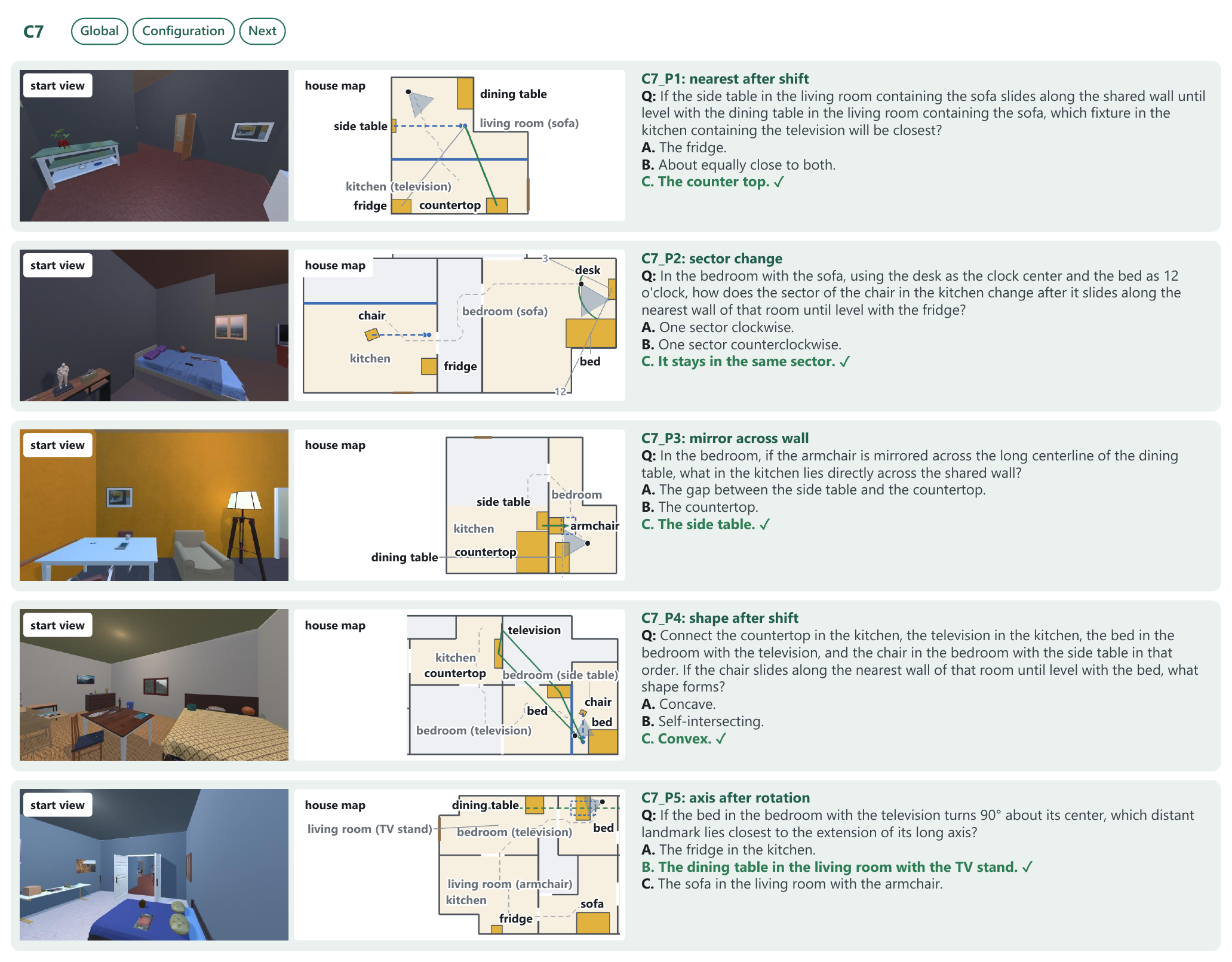}
  \caption{\textbf{One episode of each C7 paradigm} (Global, Configuration, Next), shown as in \cref{fig:par_c5}.}
  \label{fig:par_c7}
\end{figure*}

\begin{figure*}[t]
  \centering
  \includegraphics[width=\textwidth]{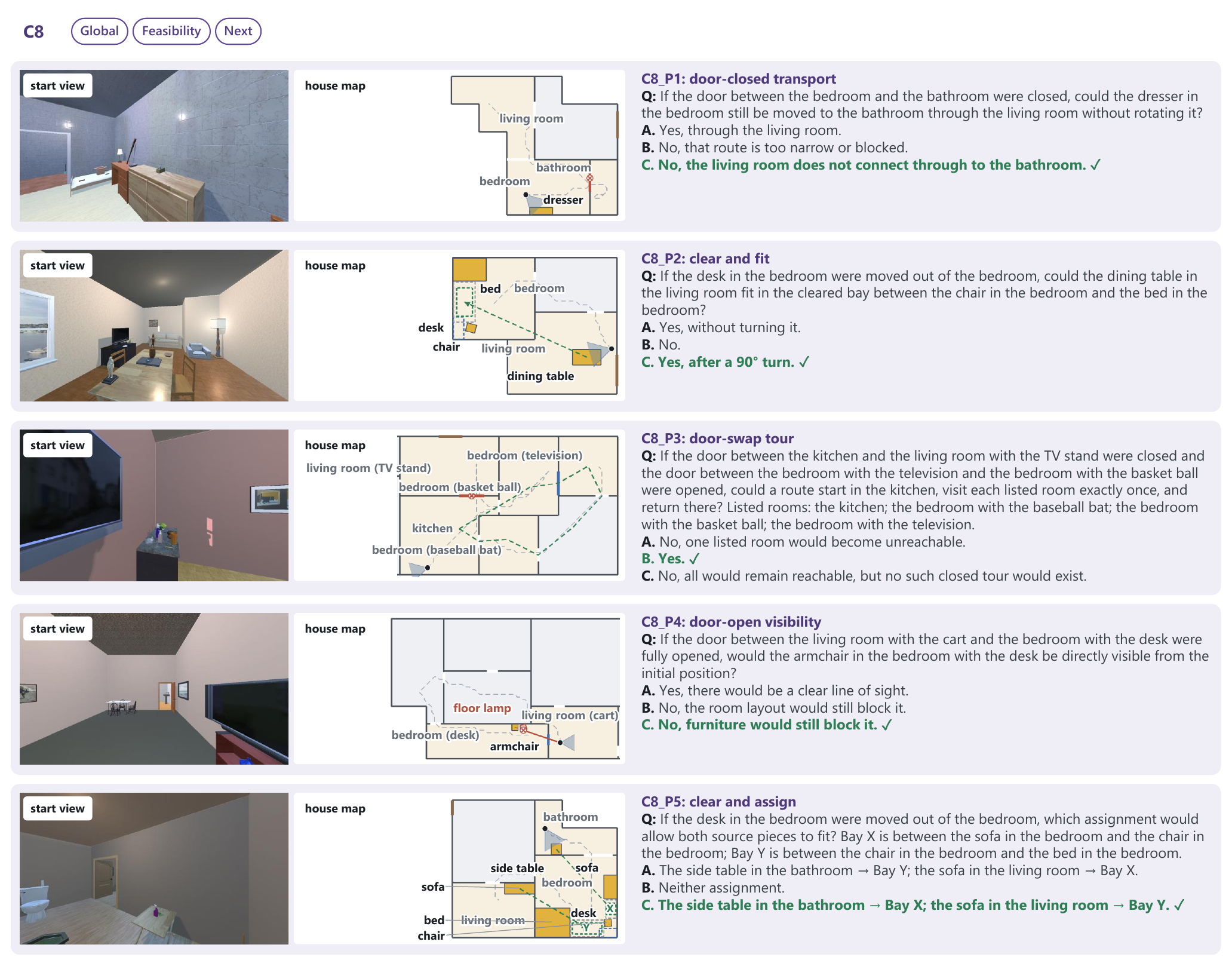}
  \caption{\textbf{One episode of each C8 paradigm} (Global, Feasibility, Next), shown as in \cref{fig:par_c5}.}
  \label{fig:par_c8}
\end{figure*}

Each category contains five distinct paradigms.
For each paradigm we describe the entities, how the answer is derived, the start view and an example question, and \cref{fig:par_c1,fig:par_c2,fig:par_c3,fig:par_c4,fig:par_c5,fig:par_c6,fig:par_c7,fig:par_c8} show one episode of each paradigm.

\subsection{C1: Local, Geometric Configuration, Current}
\label{sec:app_c1}

C1 asks for a metric relation in the current scene of one room, such as a distance, an angle, an orientation, an area or a midpoint.
The start view is chosen so that reading the relation directly off the image gives an incomplete or wrong answer.

\paragraph{C1\_P1: distance.}
\emph{Entities.} Three objects in a rough row on a table, countertop or desk; the middle one is the reference.
\emph{Answer.} The endpoint that is horizontally closer to the reference, or about equally far when the two distances nearly match; layouts close to either boundary are rejected.
\emph{Start view.} Low and nearly along the row, so that the gaps are foreshortened or one endpoint is hidden.
\emph{Example.} ``The alarm clock lies between the basketball and the tissue box. In actual physical distance, which object is closer to the alarm clock: the basketball or the tissue box, or are they roughly equally far?''

\paragraph{C1\_P2: corner angle.}
\emph{Entities.} Three objects on one support, one of them named as the vertex.
\emph{Answer.} Whether the angle at the vertex between the other two objects is acute, right or obtuse, with each class well separated from the others.
\emph{Start view.} Low, with the line of sight close to the support plane, so that the angle seen in the image falls in a different class from the physical one.
\emph{Example.} ``Ignoring how the corner happens to look from where you are standing, classify the true angle formed at the alarm clock by the mug and the cup: acute, right, or obtuse?''

\paragraph{C1\_P3: relative orientation.}
\emph{Entities.} Two elongated objects on one support.
\emph{Answer.} The smaller angle between the objects' horizontal long axes: about 30$^\circ$, about 45$^\circ$ or about 60$^\circ$.
\emph{Start view.} One or both objects strongly foreshortened, so that the angle measured on the image points to a wrong class.
\emph{Example.} ``Ignoring perspective foreshortening, what is the smaller physical angle between the horizontal major axes of the remote control and the bread: about 30 degrees, about 45 degrees, or about 60 degrees?''

\paragraph{C1\_P4: footprint.}
\emph{Entities.} Two objects of the same type on one support, named by their side in the start view.
\emph{Answer.} Which object covers the larger area of its support, or about the same.
\emph{Start view.} The two objects stand at different depths, so that their apparent size does not reveal the answer.
\emph{Example.} ``Compare the box that initially appears on the left and the box that initially appears on the right as physical objects. Which one actually takes up more space on the surface it stands on, or do they take up about the same amount?''

\paragraph{C1\_P5: midpoint.}
\emph{Entities.} Two anchors and three candidate objects on one support.
\emph{Answer.} The candidate closest to the physical midpoint of the two anchors, with a clear margin over the runner-up.
\emph{Start view.} Low and close to one anchor, so that the midpoint read off the image lies nearest to a wrong candidate.
\emph{Example.} ``Find the true physical midpoint between the tissue box and the kettle across the surface. Which candidate---the alarm clock, the cup, or the mug---is physically closest to that midpoint?''

\subsection{C2: Local, Spatial Feasibility, Current}
\label{sec:app_c2}

C2 asks whether a collision-free configuration or motion exists in the current scene of one room, such as a passage, a final placement or an extraction maneuver.
The start view is oblique to the relevant structure, so that the dimensions that decide the answer cannot be read directly off the image.

\paragraph{C2\_P1: aperture passage.}
\emph{Entities.} A television, window or painting as the target, resting on a TV stand, desk or dresser, and the open doorway nearest that support.
\emph{Answer.} Whether the target fits within the doorway's clear width and height with its broad face parallel to the opening, as is or after a rotation within that plane: passes as is, passes only after in-plane rotation, or cannot pass.
\emph{Start view.} Far and oblique, so that the target and the doorway are identifiable but not metrically comparable.
\emph{Example.} ``Can the television on the TV stand pass through the doorway nearest that television with its broad face kept parallel to the opening? It may slide and rotate in the doorway plane, but may not tilt.''

\paragraph{C2\_P2: cavity insertion.}
\emph{Entities.} A microwave, safe or open cubby as the cavity, and a small household object such as an alarm clock, book or kettle.
\emph{Answer.} Whether the upright object fits within the cavity's clear width, height and usable depth with a margin when slid straight in, either as oriented or after one $90^\circ$ turn about the vertical axis: fits as oriented, fits only after the turn, or fits in neither orientation.
\emph{Start view.} Oblique to the cavity opening, so that the opening appears foreshortened.
\emph{Example.} ``Keeping the alarm clock upright, can it slide straight into the open microwave? It may turn $90^\circ$ about the vertical axis before insertion, but not after.''

\paragraph{C2\_P3: fixed-face placement.}
\emph{Entities.} A target such as a laptop, toaster or book, and a U-shaped pocket formed by three pieces of furniture such as side tables, ottomans or footstools.
\emph{Answer.} Whether the target, with its current face down, fits inside the pocket and clear of the furniture at some position and horizontal angle. The best clearance and the range of such poses set the class: fits with room to spare, fits only in a tight range of poses, or cannot fit.
\emph{Start view.} At a moderate distance and oblique to the pocket's opening, so that the pocket appears foreshortened.
\emph{Example.} ``Keeping the same face of the laptop down, can it be placed completely inside the U-shaped gap of the three side tables? It may be turned to any horizontal angle.''

\paragraph{C2\_P4: support-face choice.}
\emph{Entities.} Four objects bounding an irregular region on a dining table, coffee table or desk, and an alarm clock, toaster or tissue box as the target.
\emph{Answer.} Whether the target can be lowered vertically into the region without collision at some position and yaw, first with its current face down and otherwise with another stable face down: current face down, only with a different face down, or no allowed face.
\emph{Start view.} Oblique and crouched rather than top-down, so that the region appears foreshortened.
\emph{Example.} ``Can the alarm clock be lowered vertically into the gap between the four books? Any stable face and any yaw are allowed; it cannot slide in from the side.''

\paragraph{C2\_P5: directional extraction.}
\emph{Entities.} A long object lying in the gap between two static objects, with a blocker beyond one end; the requested exit end is named as nearer to or farther from the start camera.
\emph{Answer.} Whether the long object, kept flat, can move without collision until its whole footprint lies beyond the requested end, trying motions without a turn before motions with one: straight out without turning, only by turning while moving, or cannot be fully moved out.
\emph{Start view.} Oblique to the gap axis, so that the gap appears foreshortened.
\emph{Example.} ``Can the television that sits between two TV stands be moved completely out of the gap through the end farther from the camera in the initial view? It must stay flat on the floor; leaving through the other end does not count.''

\subsection{C3: Local, Geometric Configuration, Next}
\label{sec:app_c3}

C3 states one rigid change in one room, a rotation, a mirrored placement or a translation, and asks for a geometric relation after it.
The start view is low and grazing, along an axis of the layout, or close to one of the involved objects, so that the layout is seen only in part or strongly foreshortened.

\paragraph{C3\_P1: pivoted rotation.}
\emph{Entities.} An elongated utensil, such as a knife, fork, ladle or spatula, and two candidate objects on the same support; the utensil's pivot end is named by its distance from the start view.
\emph{Answer.} The utensil is rotated about its pivot end by the stated angle, clockwise or counterclockwise as seen from above. The distances from its other end to the two candidates are then compared, with the classes well separated: candidate A is nearer, both are about equally far, or candidate B is nearer.
\emph{Start view.} Grazing and nearly along the utensil's axis, or close to one of the candidates, so that the utensil's length and its distances to the candidates are distorted by perspective.
\emph{Example.} ``If the ladle were rotated 60 degrees counterclockwise about the end that is closer to the initial view, which would then be nearer its other end: A, the apple, or B, the tomato?''

\paragraph{C3\_P2: mirrored placement.}
\emph{Entities.} A source object and two candidate objects on an elongated coffee table, desk or dining table.
\emph{Answer.} The source is moved to the mirror image of its position across the table's long centerline, and its new distances to the two candidates are compared: candidate A is nearer, both are about equally far, or candidate B is nearer.
\emph{Start view.} Low and oblique, along the table's axis, or close to the source, so that distances on the tabletop are distorted by perspective.
\emph{Example.} ``If the apple on the dining table holding the apple, bowl, and alarm clock were placed at its mirror-symmetric position across that table's longitudinal centerline, which candidate would be closer afterward: A, the bowl on the same table, or B, the alarm clock on the same table?''

\paragraph{C3\_P3: facing-ray crossing.}
\emph{Entities.} An armchair, a chair, and two named landmarks whose midpoint is an empty floor position.
\emph{Answer.} The armchair is translated without rotation to the landmarks' midpoint, and its forward-facing ray is compared with the chair's: the rays cross in front of both, the lines through them cross but not in front of both, or the rays are parallel in the same direction.
\emph{Start view.} Close to the furniture, low and flat, or a front view along an axis, so that the scene is seen only in part.
\emph{Example.} ``If the armchair were translated, with no rotation, to the empty midpoint between the house plant and the floor lamp, how would its forward-facing ray then relate to that of the chair?''

\paragraph{C3\_P4: anchor quadrant.}
\emph{Entities.} A footstool or a dog bed as the target, a chair or an armchair as the anchor, identified by its position in the initial view when the room has two of them, and two named landmarks whose midpoint is an empty floor position.
\emph{Answer.} The quadrants are centered on the anchor and defined in its own frame: front is the direction the anchor faces, and right is the right-hand side of a person sitting in it, whichever way the viewer or any other chair faces. The target is placed at the landmarks' midpoint, well inside one quadrant, and the answer is the quadrant that contains it: front-left, front-right, rear-left or rear-right.
\emph{Start view.} Close to an object or low and flat, so that the scene is seen only in part. From the start view, the quadrant in the viewer's own frame differs from the correct one in the anchor's frame.
\emph{Example.} ``Imagine sitting in the chair closer to the initial view. Using your own front and right as you sit, the floor around that chair splits into four quadrants: front-left, front-right, rear-left, and rear-right. If the footstool were placed at the empty midpoint between the house plant on the floor and the floor lamp, which quadrant would contain it?''

\paragraph{C3\_P5: polygon convexity.}
\emph{Entities.} Four tabletop objects on a coffee table, desk or dining table, forming the ordered quadrilateral $A \to B \to C \to D$, and two further objects that mark an empty destination for $D$.
\emph{Answer.} Vertex $D$ is moved to the destination, and the answer is whether the quadrilateral, which is convex before the change, remains convex, becomes concave, or has three consecutive collinear vertices.
\emph{Start view.} Close to a vertex, aligned with an edge, or grazing along the table, so that at least one vertex is hidden or all four are strongly foreshortened.
\emph{Example.} ``On the dining table holding the four vertex objects and shaker pair, let the ordered polygon have A=the apple vertex, B=the bowl vertex, C=the mug vertex, and D=the alarm clock vertex. Suppose D were placed with its center at the empty tabletop position midway between the paired salt and pepper shakers. After this change, would A$\to$B$\to$C$\to$D remain convex, become concave, or have three consecutive collinear vertices?''

\subsection{C4: Local, Spatial Feasibility, Next}
\label{sec:app_c4}

C4 asks for the first event that follows a stated physical change in one room: where a falling, sliding or swinging body first meets something, or whether a support stays level.
The start view is chosen so that the geometry deciding this event is foreshortened or partly hidden.

\paragraph{C4\_P1: drop into opening.}
\emph{Entities.} A target (an apple, tomato or mug) on a side table or stool with open space below it, and a bowl beneath.
\emph{Answer.} With the support removed, the target falls straight down, and the position of its horizontal footprint relative to the bowl's opening and rim decides the outcome: falls into the bowl, hits the rim or misses the bowl.
\emph{Start view.} Crouched, near the target or its drop axis, or low and grazing, so that the target's position over the bowl's opening is hard to judge.
\emph{Example.} ``If the supporting side table were removed and the apple fell straight down, what would happen?''

\paragraph{C4\_P2: ramp landing.}
\emph{Entities.} A flat target, such as a book, at rest on a ramp that leads onto a level platform, and two markers, a mug and a bowl, on the floor beyond the platform's edge, to the side of the trajectory.
\emph{Answer.} With the ramp and platform frictionless, the target slides without rotating, leaves the platform edge horizontally at a speed set by its starting height above the platform, and falls to the floor. The answer is where its leading edge lies at first floor contact: before the mug's center, between the two centers or beyond the bowl's center.
\emph{Start view.} Mostly crouched, near the launch axis, the ramp or the markers, or low and grazing, so that distances along the launch direction are hard to judge.
\emph{Example.} ``If the ramp and platform became frictionless and the book slid without rotating, falling freely as soon as its center passed the platform edge, where would the book's leading edge be at first floor contact, relative to the mug's center and the bowl's center?''

\paragraph{C4\_P3: slide collision.}
\emph{Entities.} A target (such as a book) and two obstacles (a mug and a bowl) on one table, and a landmark or the table's center that sets the direction of the slide.
\emph{Answer.} The target's full footprint slides along that direction without rotating until it first meets an obstacle or leaves the tabletop: hits the mug first, hits the bowl first or hits neither and leaves the table.
\emph{Start view.} Crouched, with a grazing line of sight, compressed depth or a viewpoint near the slide axis, so that distances on the tabletop are foreshortened.
\emph{Example.} ``On the tabletop that holds a book, a mug, a bowl and a vase, if the book slid straight across it along the line through the tabletop's center, without rotating, what would happen?''

\paragraph{C4\_P4: hinge sweep.}
\emph{Entities.} An open microwave and two obstacles, an apple and an alarm clock.
\emph{Answer.} The door swings shut about its hinge, and the first obstacle that its volume overlaps both horizontally and vertically gives the answer: hits the apple first, hits the alarm clock first or closes without hitting either.
\emph{Start view.} Mostly crouched, with the door, the microwave or other objects in the foreground, or from an edge-on or low, grazing viewpoint, so that the door and the obstacles are partly hidden or foreshortened.
\emph{Example.} ``If the microwave door closed, what would happen?''

\paragraph{C4\_P5: support-removal stability.}
\emph{Entities.} A uniform board lying flat on four identical cups on a table, with the cup rims forming an irregular convex quadrilateral.
\emph{Answer.} Removing a cup leaves the board level if the board's center lies, with a clear margin, inside the region spanned by the rim contacts of the other three cups. Exactly one of the three listed cups, named by their distance rank from the camera in the start view, passes this test: the closest, one middle cup or the farthest.
\emph{Start view.} Standing and looking down, so that the board hides the cups, or crouched and level, so that the cups overlap in depth.
\emph{Example.} ``A uniform board lies flat on four identical cups, ranked by distance from the camera in the initial view. If exactly one listed cup were removed, which cup's removal would leave the board level?''

\subsection{C5: Global, Geometric Configuration, Current}
\label{sec:app_c5}

C5 asks for a geometric relation among premises in two or more rooms of the current house: which rooms share a wall, the bearing of a distant object, the missing corner of a parallelogram, an overlap through a wall or the farthest pair.
The start view shows one anchor of the question; since no single view shows every premise, the agent must carry positions from room to room into one frame.

\paragraph{C5\_P1: shared wall.}
\emph{Entities.} Three rooms, each named by its type when that type is unique in the house and otherwise by an object it contains.
\emph{Answer.} Of the three pairs of rooms, the one whose outlines coincide along a stretch of wall with no door, archway or opening; the other pairs share no wall or touch only at a corner.
\emph{Start view.} Shows one of the three rooms; the other two lie elsewhere in the house.
\emph{Example.} ``Among the bathroom, the living room, and the bedroom with the armchair, which two directly share a solid interior wall with no doorway between them?''

\paragraph{C5\_P2: clock bearing.}
\emph{Entities.} An origin, a reference and a target object, the target in another room.
\emph{Answer.} On a clock centered at the origin with twelve o'clock pointing toward the reference, the quarter sector that contains the target, which lies well clear of every sector boundary. Each question lists the correct sector and two others among 12--3, 3--6, 6--9 and 9--12 o'clock.
\emph{Start view.} Shows the origin and the reference but not the target, which lies several doorways and turns away.
\emph{Example.} ``Treat the TV stand in the living room as a clock center, with 12 o'clock pointing toward the armchair in the living room. Ignoring walls, which clock sector contains the bed in the bedroom with the desk?''

\paragraph{C5\_P3: missing corner.}
\emph{Entities.} Three vertex objects $A$, $B$ and $C$ and three candidates, spread over three to six rooms.
\emph{Answer.} Viewed from above, the candidate closest to the missing corner of the parallelogram, opposite $A$, with a clear margin over the runner-up; the other two candidates correspond to the corners obtained with a wrong common vertex.
\emph{Start view.} Shows one of these objects; the others are spread over several rooms.
\emph{Example.} ``Viewed from above, let A be the fridge in the kitchen, B be the dining table in the living room with the armchair, and C be the bed in the bedroom with the TV stand. In the parallelogram, A is adjacent to both B and C. Which candidate is closest to the missing fourth corner?''

\paragraph{C5\_P4: through-wall overlap.}
\emph{Entities.} A target against a solid wall shared by two rooms, and three candidates against the other face of that wall.
\emph{Answer.} Projecting each footprint onto the wall gives one interval per object, and the answer is the candidate whose interval overlaps the target's most, with a clear margin over the runner-up.
\emph{Start view.} Shows one side of the shared wall; the other side lies in the adjoining room.
\emph{Example.} ``The toilet in the bathroom is against a shared wall. Which item on the opposite side would overlap it most under straight through-wall projection?''

\paragraph{C5\_P5: farthest pair.}
\emph{Entities.} Three landmarks in three different rooms.
\emph{Answer.} Of the three pairs of landmarks, the one whose footprint centers lie farthest apart in straight-line horizontal distance, ignoring walls, with a clear margin over the runner-up.
\emph{Start view.} Shows one of the three landmarks; the other two lie in further rooms.
\emph{Example.} ``Ignoring walls and walking routes, which landmark pair is farthest apart in straight-line horizontal distance across the floor plan?''

\subsection{C6: Global, Spatial Feasibility, Current}
\label{sec:app_c6}

C6 asks whether furniture can be moved or placed across rooms in the current house, or in which order rooms can be reached through its doorways.
The start view is taken standing in the start room, while the premises lie in several rooms.

\paragraph{C6\_P1: fixed-route transport.}
\emph{Entities.} A piece of furniture in the start room and a route through at least three rooms, ending in a destination room.
\emph{Answer.} How far the piece gets along the route by translation alone, with its whole footprint checked at every doorway: the full route, past the first exit but blocked later, or blocked at the first exit.
\emph{Start view.} Taken in the start room; the doorways along the route lie beyond it.
\emph{Example.} ``If the dresser in the starting bedroom could only be translated, how far could it follow this route: starting bedroom $\to$ bedroom with house plant $\to$ bedroom with desk?''

\paragraph{C6\_P2: alternative routes.}
\emph{Entities.} A piece of furniture, its room, a destination room and two routes between them that share only their endpoints.
\emph{Answer.} Which route the piece can follow, with both routes checked as in P1 from the same starting orientation: Route 1 only, Route 2 only or neither route.
\emph{Start view.} Shows the start room, where both routes begin; the routes and their different bottlenecks span several rooms.
\emph{Example.} ``From the starting living room to the bedroom with the TV stand, if the sofa can only be translated, which route works? 1. directly. 2. via the bedroom with the basketball and the bedroom with the side table.''

\paragraph{C6\_P3: remote placement.}
\emph{Entities.} A piece of furniture in the start room and a row of three pockets in another room, each closed on three sides and open at its mouth.
\emph{Answer.} The only pocket into which the piece fits, upright and in one of its two axis-aligned orientations: the left, middle or right pocket, as seen when facing the pockets.
\emph{Start view.} Shows the start room, which holds the piece; the pockets are in another room.
\emph{Example.} ``Facing the pockets in the kitchen, which one fits the dresser from the starting bedroom if axis-aligned (0$^\circ$ or 90$^\circ$) and placed anywhere inside?''

\paragraph{C6\_P4: open-route order.}
\emph{Entities.} The start room and three other named rooms; two of these rooms share a wall but no doorway.
\emph{Answer.} The only order in which a walk from the start room through open doorways can enter the three rooms, crossing only unnamed rooms or the start room: one of three orders of these rooms.
\emph{Start view.} Shows the start room; the named rooms and the doorways between them lie elsewhere in the house.
\emph{Example.} ``Beginning in the starting bedroom and walking only through doorways, which order enters each of the three named rooms exactly once? Other rooms, including the starting bedroom, may be crossed freely.''

\paragraph{C6\_P5: multi-piece assignment.}
\emph{Entities.} Three pieces of furniture from three different rooms and three pockets in one destination room, built as in P3.
\emph{Answer.} The only assignment in which every piece fits its pocket as in P3; the options are this assignment and its two cyclic shifts.
\emph{Start view.} Shows the start room; the three pieces stand in different rooms, so their sizes must be carried from room to room.
\emph{Example.} ``Facing the pockets in the kitchen, which assignment fits the three pieces into the left, middle, and right pockets?''

\subsection{C7: Global, Geometric Configuration, Next}
\label{sec:app_c7}

C7 asks for a geometric relation between an object and objects in other rooms after a stated change to it: a slide along a wall, a reflection or a quarter turn.
The start view is taken in a room with some of the premises and leaves the others out of view, and since the change never happens, no view shows the object in its new pose.

\paragraph{C7\_P1: nearest after shift.}
\emph{Entities.} A source object and a reference in one room, and two fixtures in the next room across their shared wall.
\emph{Answer.} The source slides parallel to the wall between its room and the fixtures' room, keeping its distance from that wall, until it is level with the reference. The answer is the fixture clearly closer to the source's new position, or about equally close when the two distances nearly match.
\emph{Start view.} Shows the source and the reference but not the fixtures beyond the shared wall.
\emph{Example.} ``If the side table in the living room containing the sofa slides along the shared wall until level with the dining table in the living room containing the sofa, which fixture in the kitchen containing the television will be closest?''

\paragraph{C7\_P2: sector change.}
\emph{Entities.} An origin and a reference in one room that define a clock frame as in C5\_P2, a target in another room, and a second reference for the target's slide.
\emph{Answer.} The target slides parallel to its nearest wall until it is level with the second reference. The answer is how the target's quarter sector changes, with both positions clear of the sector boundaries: one sector clockwise, one sector counterclockwise or the same sector.
\emph{Start view.} Shows the origin and the reference of the clock frame but not the target in the other room.
\emph{Example.} ``In the bedroom with the sofa, using the desk as the clock center and the bed as 12 o'clock, how does the sector of the chair in the kitchen change after it slides along the nearest wall of that room until level with the fridge?''

\paragraph{C7\_P3: mirror across wall.}
\emph{Entities.} A target and a bed or dining table in one room, and two objects against the other face of a shared wall in the next room.
\emph{Answer.} The target's footprint is mirrored across the long centerline of the bed or table and projected onto the shared wall as in C5\_P4. The answer is what lies directly across the wall from it, clear of every boundary: the first object, the second object or the gap between them.
\emph{Start view.} Shows the target's room but not the two objects beyond the shared wall.
\emph{Example.} ``In the bedroom, if the armchair is mirrored across the long centerline of the dining table, what in the kitchen lies directly across the shared wall?''

\paragraph{C7\_P4: shape after shift.}
\emph{Entities.} Four landmarks in three or four rooms, connected in a stated order, and a reference for the slide of the fourth.
\emph{Answer.} The fourth landmark slides parallel to its nearest wall until it is level with the reference. The answer is the shape of the new quadrilateral: self-intersecting if two of its edges cross, and otherwise convex if it turns the same way at every corner and concave if not.
\emph{Start view.} Shows the fourth landmark and its reference but none of the other landmarks.
\emph{Example.} ``Connect the countertop in the kitchen, the television in the kitchen, the bed in the bedroom with the television, and the chair in the bedroom with the side table in that order. If the chair slides along the nearest wall of that room until level with the bed, what shape forms?''

\paragraph{C7\_P5: axis after rotation.}
\emph{Entities.} An elongated bed, sofa or TV stand and three landmarks in three other rooms.
\emph{Answer.} The piece turns 90$^\circ$ about its center, and the answer is the landmark closest to the line of its new long axis, with a clear margin over the other two.
\emph{Start view.} Shows the piece but none of the landmarks in the other rooms.
\emph{Example.} ``If the bed in the bedroom with the television turns 90$^\circ$ about its center, which distant landmark lies closest to the extension of its long axis?''

\subsection{C8: Global, Spatial Feasibility, Next}
\label{sec:app_c8}

C8 states a change to the house, such as closing, opening or swapping doors or removing a piece of furniture, and asks whether a transport, a placement, a tour, a line of sight or an assignment is feasible afterward.
The start view shows the house before the change, and every premise can be inspected in that state by moving between rooms.

\paragraph{C8\_P1: door-closed transport.}
\emph{Entities.} A piece of furniture, its room, a destination room joined to it by a door, and a named bypass room.
\emph{Answer.} With that door closed, whether the whole piece, moved without rotating, can still reach the destination through the bypass: yes, through the bypass; no, too narrow or blocked; or no, the bypass does not connect.
\emph{Start view.} Taken while the door is still open, so the closure must be imagined. Along the route through the bypass, a corner, an offset doorway or clutter can block the piece even where each doorway looks wide enough.
\emph{Example.} ``If the door between the bedroom and the bathroom were closed, could the dresser in the bedroom still be moved to the bathroom through the living room without rotating it?''

\paragraph{C8\_P2: clear and fit.}
\emph{Entities.} A piece of furniture in one room, and in another room a bay bounded by a wall and two pieces of furniture, with one open mouth and a blocker inside it.
\emph{Answer.} With the blocker removed, whether the piece's footprint fits inside the cleared bay: yes, without turning; yes, after a 90$^\circ$ turn; or no.
\emph{Start view.} Taken while the blocker is still in the bay, so the cleared bay must be imagined and compared with the piece in the other room.
\emph{Example.} ``If the desk in the bedroom were moved out of the bedroom, could the dining table in the living room fit in the cleared bay between the chair in the bedroom and the bed in the bedroom?''

\paragraph{C8\_P3: door-swap tour.}
\emph{Entities.} A door to be closed, a door to be opened, four listed rooms including the start room, and the rooms on both sides of each door.
\emph{Answer.} After the swap, whether a closed tour from the start room can visit each listed room exactly once, crossing unlisted rooms freely: yes; no, a listed room becomes unreachable; or no, all listed rooms stay reachable but no such tour exists.
\emph{Start view.} Taken before the swap, so these rooms must be inspected one by one and their connections after the swap imagined.
\emph{Example.} ``If the door between the kitchen and the living room with the TV stand were closed and the door between the bedroom with the television and the bedroom with the basket ball were opened, could a route start in the kitchen, visit each listed room exactly once, and return there? Listed rooms: the kitchen; the bedroom with the baseball bat; the bedroom with the basket ball; the bedroom with the television.''

\paragraph{C8\_P4: door-open visibility.}
\emph{Entities.} A closed door, a target object in another room, and the agent's start position.
\emph{Answer.} With the door fully open, whether sight lines from the start position at eye height reach the target, and otherwise what blocks them first: a clear line of sight; blocked by the room layout; or blocked by furniture.
\emph{Start view.} Taken from the start position itself while the door is still closed, with the target several rooms away, so the target must be inspected through another route.
\emph{Example.} ``If the door between the living room with the cart and the bedroom with the desk were fully opened, would the armchair in the bedroom with the desk be directly visible from the initial position?''

\paragraph{C8\_P5: clear and assign.}
\emph{Entities.} Two pieces of furniture $A$ and $B$ in two different rooms, and two bays $X$ and $Y$ in a destination room with a blocker that forms no side of either bay.
\emph{Answer.} With the blocker removed, which assignment of the pieces to the bays lets both fit, each at its current orientation or turned by 90$^\circ$: $A$ to $X$ and $B$ to $Y$; $A$ to $Y$ and $B$ to $X$; or neither assignment.
\emph{Start view.} Taken while the blocker still stands in the destination room, where it affects which piece fits which bay, so the fit after its removal must be imagined.
\emph{Example.} ``If the desk in the bedroom were moved out of the bedroom, which assignment would allow both source pieces to fit? Bay X is between the sofa in the bedroom and the chair in the bedroom; Bay Y is between the chair in the bedroom and the bed in the bedroom.''

\FloatBarrier
\section{Evaluation Details}
\label{app:evaluation}

\paragraph{Protocol.}
At every turn, a model receives the input sketched in the box and returns one JSON object; [image] marks a rendered RGB view (1280$\times$720, 90$^\circ$ vertical field of view).

\begin{tcolorbox}[enhanced, colback=white, colframe=tkframe, boxrule=0.6pt, arc=1.5pt, left=4pt, right=4pt, top=3pt, bottom=3pt, fontupper=\footnotesize\raggedright]
\textbf{System.} ``You are an embodied agent in a 3D indoor house, seeing through a first-person camera, and you must answer a multiple-choice spatial question. You can explore freely.'' Then the output format, and the instructions to stop when confident enough to answer and to try another action after a failed one.\\[2pt]
\textbf{Turn $t$.} History: every earlier step with its action, answer, confidence, reasoning and whether the action succeeded.\\
Past views: [image$_1$] \dots\ [image$_5$]\quad Current view: [image$_6$]\\
Rules: at least 3 actions before \texttt{stop} and at most $N$ in all; move forward, backward, left or right by 0.25\,m; turn left or right by 15$^\circ$; look up or down by 15$^\circ$; crouch; stand; moves fail when blocked.\\
Question: \textit{question text}\quad Options: A.\,\dots\ \ B.\,\dots\ \ C.\,\dots\\[2pt]
\textbf{Output.} \texttt{\{"reasoning": <at most 40 words>, "action": <one action or stop>, "answer": <not sure|A|B|C>, "confidence": <0--1>\}}; the answer given with \texttt{stop} is scored.\\[2pt]
\textbf{At the budget.} The same history, views, question and options, with the request to return only \texttt{\{"type": "answer", "answer": <A|B|C>\}}.
\end{tcolorbox}

The budget $N$ is 1.25 times the 90th-percentile length of the known-map shortest path to the premises, which gives 30 actions for Local questions and 60--150 for Global ones.
All open models use the same decoding (temperature 0.2, top-p 0.9) with thinking disabled, GPT-6 Astra runs at medium reasoning effort, and a reply that cannot be parsed is requested again up to twice and otherwise scored wrong.

\paragraph{Hardware and software.}
The open models are served with vLLM 0.29.0 on NVIDIA H100 GPUs, and GPT-6 Astra is queried through the OpenAI API.
The houses are rendered by AI2-THOR 5.0.0, and every episode stores the seeds that generate it, from the house and the inserted assets to the layout, the start view, the template and the option order.

\paragraph{Independence baseline.}
A model that prefers one answer class can move away from chance without using the scene.
We therefore compare each model $m$ with the accuracy it would reach if it kept its own answer preferences but ignored the scene,
\begin{equation}
  b_m = \frac{1}{|E|} \sum_{p} n_p \sum_{c} \hat{\pi}_{m,p}(c)\, \rho_p(c),
  \label{eq:independence}
\end{equation}
where $n_p$ is the number of episodes of paradigm $p$, $\hat{\pi}_{m,p}(c)$ the share of the model's answers in $p$ that choose class $c$, and $\rho_p(c)$ the share of episodes in $p$ whose correct answer has class $c$.
On Local questions every open model lies within $-1.6$ to $+2.3$ points of $b_m$, and none of the eleven excesses is significant after Holm correction, while GPT-6 Astra exceeds its own baseline by $30.5$ points on Local and $17.5$ points on Global questions.

\paragraph{Statistical tests.}
Accuracies are compared with chance by binomial tests and with each other by permutation tests that shuffle answers among the episodes of each paradigm (2{,}000 permutations), with Holm correction across models and scopes.
Agent and protocol runs on the same episodes are compared with exact McNemar tests, and the pooled comparison over three models with a sign-flip test on per-episode sums (20{,}000 permutations).

\paragraph{Stage criteria.}
All stages are computed by rule from the simulator's logs.
S1 requires that at least 50\% of the navigation actions are rejected; with thresholds of 30\% and 70\% the five models that cannot act keep 46--88\% of their Global episodes in S1, against at most 0.6\% for GPT-6 Astra.
For Global questions, S2 counts premise rooms other than the start room, because every Global episode has a premise in the start room, and counting it would mark agents that never move as having reached the evidence.

\paragraph{Premise legibility.}
To check the reached stage, we re-render every view that an agent logged with instance segmentation, and count a premise object as legible when its mask meets the size thresholds that the generator uses to select views.
At least half of the premise objects are legible in 88.5\% of the reached Local and 88.2\% of the reached Global episodes, and in these GPT-6 Astra answers wrongly as often as in all its reached Local episodes (36.6\% against 36.4\%).
Reaching the premises thus means that the agent's views show them, not that it interprets them correctly in 3D.

\paragraph{Thinking mode.}
The open models run with thinking disabled in the main evaluation, and we additionally evaluate three of them with thinking on: Qwen3.8-27B at medium reasoning effort, and Qwen3.6-35B-A3B and Gemma-4-31B with 4{,}096 thinking tokens per turn, on \core{} with the prompt, actions, budgets and answer format unchanged.
The results in \cref{tab:thinking} show that the difference is small: accuracy changes by at most four points and no change is significant.
On C1, 79--84\% of wrong answers still pick the image-plane option, so thinking does not remove image-plane anchoring.

\begin{table}[t]
  \centering
  \caption{\textbf{Thinking changes accuracy only slightly.} Accuracy (\%) of three open models on \core{} with thinking off and on, and the change.}
  \label{tab:thinking}
  \small
  \begin{tabular}{@{}lccc@{}}
    \toprule
    Model & Off & On & Change \\
    \midrule
    Qwen3.8-27B & 34.0 & 31.5 & $-2.5$ \\
    Qwen3.6-35B-A3B & 37.0 & 40.5 & $+3.5$ \\
    Gemma-4-31B & 33.0 & 37.0 & $+4.0$ \\
    \bottomrule
  \end{tabular}
\end{table}

\section{Additional Analyses}
\label{app:analyses}

\boldheader{In C7, GPT-6 Astra struggles both to assemble the premises and to carry the change into their relation.}
GPT-6 Astra scores 39.2\% in C7, 13.2 points below C5, which asks the same kind of question without a change, while it keeps 51.2\% in C8.
It uses its whole action budget in 51\% of C7 episodes, against 30--37\% in the other Global categories, so it often answers before it has assembled the premises.
When one wrong option is the answer for the unchanged scene, it picks that option in 58\% of its errors, against 50\% by chance.

\section{Agentic Harnesses}
\label{app:harness}

\paragraph{Adaptation and decoding.}
Each adapted harness keeps its own loop and acts through the benchmark's actions.
Each of VISTA's requests carries the current view and up to five frames or crops that the agent chooses to inspect, and its memory keeps every earlier view, so the agent can retrieve and inspect any of them.
SpatialClaw's agent writes one code cell per step, with a budget of the episode's actions plus 30 code cells; its planner sees the start view, and its tools include depth estimation and segmentation (Depth Anything 3 and SAM3).
Both agents use the protocol's decoding and its forced choice at the budget, while SpatialClaw's planner and tools keep their original settings.

\paragraph{Failure modes.}
Each failed episode gets the first mode that applies.
\emph{Cannot act or loops}: the episode is in S1, or it ends in S2 and the agent revisits poses at a rate of at least 0.64 while using at least 95\% of its budget, repeats an identical call at least five times, or (SpatialClaw) fails in at least 40\% of its code cells.
\emph{Never sets out} and \emph{explores, premises not reached} split the remaining episodes that end in S2, whose premises are not reached by the criterion of \cref{sec:ladder}, by whether the agent explores at all.
For reached-and-wrong episodes, an LLM judge (Gemma-4-31B at temperature 0, with a fixed rubric and the oracle's deciding quantities) reads the agent's notes: \emph{misreads a premise} if they state a fact about a premise object that the scene contradicts, \emph{misreasons from correct premises} if the stated facts agree with the scene and the conclusion does not follow, and \emph{answers without the premises} if they state no fact about the premise objects.
The thresholds were fixed on a calibration subset (25\% of \core{}) before the other episodes were read, and a second judge prompt agrees with the first on 85\% of 40 episodes ($\kappa = 0.71$).
To verify the judge, we labeled 100 reached-and-wrong episodes by hand, drawn from the nine \core{} runs of \cref{sec:harness}.
The annotator assigns one of the three modes by the judge's rubric, without access to the judge's labels.
The judge reads only the notes and does not see the images, and it also judges its own backbone.
Its label matches the human label in 84 of the 100 episodes.

\paragraph{Navigation measures.}
An agent leaves the start room when any logged pose lies outside the start room's polygon, and it stands up when it reaches the standing posture from a crouched start; both are computed on the same \core{} episodes as \cref{tab:harness}.
To rate SpatialClaw's plans on the 100 Global \core{} episodes per backbone, an LLM judge (Gemma-4-31B at temperature 0, with a fixed rubric) marks a plan as sound when it names every premise room and calls for leaving the start room; whether the agent follows the plan is computed by rule, by matching the planned rooms to room identifiers through the question's wording and comparing them with the rooms that the agent's logged poses enter.
For VISTA's scene model, the same judge reads the last version of the memory files and marks whether they list every premise room, and rules give when the agent writes to memory, when it re-inspects a past view and when it enters a new room.

\paragraph{Design directions.}
The directions of \cref{sec:frontier,sec:harness} can be built from existing components.
For closed-loop execution, the harness turns the planner's rooms into subgoals, each with the doorway that leads to it, checks after every step whether the agent has entered the next room, replans from the current room when it has not, and keeps the rejected moves keyed by position and heading, so that it removes them from the options at that pose and turns to look for a doorway after repeated rejections.
A premise-indexed memory creates one entry per premise named in the question, fills it with the premise's 3D position in a shared frame of the house, computed from depth and the agent's pose, and links it to the view that shows it; it is written whenever a premise comes into view or a new room is entered and is retrieved by premise name.
For view selection, the harness moves the agent, before it reads a metric relation, to a view in which the plane of the relation faces the camera, so that distances and angles are not distorted by perspective, such as standing and looking down at a tabletop or facing an opening, and where depth is available, it compares the image reading with the 3D one and takes another view when they disagree.

\end{document}